\def\MTSFMCleanCopy{1}
\documentclass[11pt]{article}
\ifdefined\pdfminorversion\pdfminorversion=7\fi

\usepackage[T1]{fontenc}
\usepackage[utf8]{inputenc}
\usepackage{amsmath,amssymb}
\usepackage{mathptmx}
\DeclareMathAlphabet{\mathcal}{OMS}{cmsy}{m}{n}

\usepackage[expansion=false]{microtype}
\usepackage[a4paper,margin=1in]{geometry}
\usepackage{setspace}
\usepackage{authblk}

\usepackage{booktabs}
\usepackage{array}
\usepackage{tabularx}
\newcolumntype{P}[1]{>{\raggedright\arraybackslash}p{#1}}
\usepackage{multirow}
\usepackage{longtable}
\usepackage{graphicx}
\usepackage{float}
\usepackage{placeins}
\usepackage{needspace}
\usepackage[table]{xcolor}
\usepackage{caption}
\usepackage{subcaption}
\usepackage{tikz}
\usetikzlibrary{arrows.meta,positioning,shapes.misc,fit,calc,patterns.meta,backgrounds}
\usepackage{forest}
\usepackage{enumitem}
\setlist{nosep,leftmargin=*}

\usepackage[numbers,sort&compress]{natbib}
\usepackage[hidelinks]{hyperref}
\usepackage{url}
\usepackage[capitalise,noabbrev]{cleveref}

\newcommand{\tablesetup}{\renewcommand{\arraystretch}{1.15}\setlength{\tabcolsep}{4pt}}
\newcommand{\hd}[1]{\textbf{#1}}

\newif\ifshowrevisions
\ifdefined\MTSFMCleanCopy\showrevisionsfalse\else\showrevisionstrue\fi
\newif\ifdatarevisions
\datarevisionsfalse

\DeclareRobustCommand{\rdel}[1]{}
\DeclareRobustCommand{\rmov}[2]{}

\providecommand{\sitetask}{Liquid-Sugar}
\providecommand{\sitecompany}{a sugar manufacturer in the Republic of Korea}
\providecommand{\chemtask}{Chemical Machinery}
\providecommand{\chemcompany}{a chemical manufacturer in the Republic of Korea}

\providecommand{\MFMnewcolor}{black}
\providecommand{\MFMretained}[1]{#1}

\newif\ifdraft \drafttrue

\newcommand{\mfm}{MTSFM}
\newcommand{\pile}{Time-series PILE}

\title{\textbf{MTSFM: A Manufacturing Time-Series Foundation Model\\
from Heterogeneous Industrial Data}}

\author[1,*]{Jongwon~Kim}
\author[1,*]{Minjun~Son}
\author[1,*]{Jaechan~Lee}
\author[1]{Juyoung~Ha}
\author[1]{Junhui~Park}
\author[1]{Samuel~Yoon}
\author[2]{Byunghun~Song}
\author[1,3]{Chiehyeon~Lim}
\author[4]{Hojin~Cho}
\author[1,5,$\dagger$]{Young~Myoung~Ko}
\newcommand{\affitem}[2]{\mbox{\textsuperscript{\upshape #1}#2}}
\affil[ ]{\affitem{1}{POSTECH}\quad \affitem{2}{KETI}\quad \affitem{3}{POSCO Holdings Inc.}\quad
          \affitem{4}{Pukyong National University}}
\affil[ ]{\affitem{5}{Center for AI-Driven Next-Generation Operations Research (CANOR), POSTECH}}

\date{December 14, 2026}

\begin{document}
\maketitle

\begingroup
\renewcommand{\thefootnote}{\fnsymbol{footnote}}
\footnotetext[1]{Equal contribution.}
\footnotetext[2]{Corresponding author: Young Myoung Ko (\href{mailto:youngko@postech.ac.kr}{youngko@postech.ac.kr}).}
\endgroup

\begin{abstract}
Domain-specific foundation models are emerging in fields such as finance and healthcare to improve task performance by learning from specialized data. However, foundation models for manufacturing encounter difficulties due to heterogeneous data sources and restricted access to process information. We introduce the Manufacturing Time-Series Foundation Model (MTSFM), which supports both process forecasting and fault classification. The model is developed through continual pretraining on manufacturing and related industrial time series that we collected and preprocessed. We screen 105 candidate datasets and apply a unified 4-stage preprocessing pipeline to prepare heterogeneous records for pretraining, yielding 65 contributing datasets across 11 manufacturing domains. Statistical and embedding analyses of samples from these data reveal differences from general reference data, motivating the development of a manufacturing-specialized foundation model. We also organize manufacturing evaluation datasets into 3 public forecasting tasks and 4 fault-classification tasks. We measure forecasting errors only for variables relevant to each task, rather than all variables, and set forecast horizons to match the time scales of operational decisions. For fault classification, we design data splits considering operating conditions. Compared with the general pretrained backbone, MTSFM reduces MSE by 3.6\% on average across the 3 public forecasting tasks and increases average macro-F1 from 74.1 to 77.8 across the 4 classification tasks. In the \sitetask{} case study, MTSFM reduces saturator feed-flow forecasting MSE from 48.88 with Multistage Net, the site's process-specific model, to 46.97.

\end{abstract}

\section{Introduction}
\label{sec:intro}
Manufacturing systems collect diverse data from sensors, machines, and production records to support process monitoring \citep{yin2012comparison}, quality assessment \citep{zhao2025hierarchical}, equipment maintenance \citep{yao2023survey}, and operational decision-making \citep{chen2025realtime}. Among the collected data, time series record changes in variables such as temperature, pressure, flow, power, and vibration \citep{wang2018deep,farahani2023pattern}. Machine learning models use these measurements together with operating conditions to improve process forecasting \citep{zhu2023modelling,cho2024multistage,farahani2025forecasting}, quality estimation \citep{zhao2025hierarchical,tong2026mpss}, and fault diagnosis \citep{yin2012comparison,lai2024bearingfm,eldele2025unifault}.

\begin{figure}[t]
  \centering
  \includegraphics[width=\linewidth]{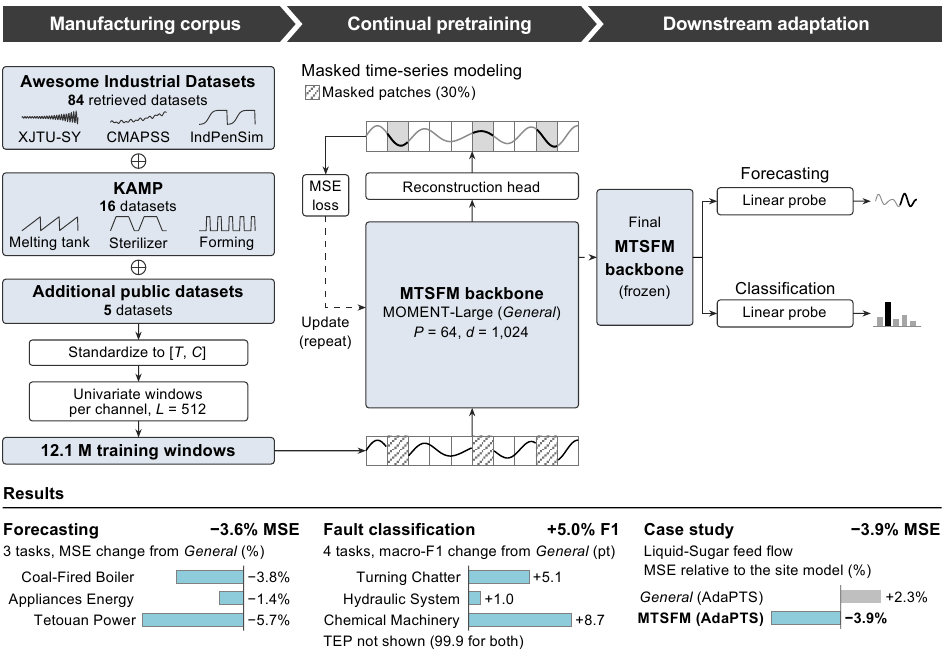}
    \caption{Overview of \mfm{} corpus construction, pretraining, downstream adaptation, and results.}
  \label{fig:pipeline}  
\end{figure}

Domain-specific time-series foundation models have been developed in finance \citep{zhu2025fincast} and healthcare \citep{mckeen2024ecgfm} to improve task performance by learning from specialized data. One approach to domain specialization is continual pretraining, which updates an existing general-purpose model using domain-relevant data \citep{gururangan2020dapt,lee2020biobert}. In time-series forecasting, continual pretraining of TimesFM on financial data improves price prediction \citep{fu2025financial}.

For manufacturing, prior work has emphasized the need for foundation models tailored to domain data and knowledge \citep{zhao2025ifm}. The \pile{}, a general time-series pretraining corpus, does not explicitly identify manufacturing as a separate domain \citep{goswami2024moment}. Public manufacturing datasets cover a limited range of applications \citep{farahani2023pattern}, while heterogeneous sources and restricted access to process information hinder data integration \citep{zhao2025ifm}. Existing manufacturing models address fault diagnosis, process forecasting, or soft sensing within their respective evaluation settings \citep{lai2024bearingfm,eldele2025unifault,sun2026timeflm,tong2026mpss}. The cited manufacturing studies provide limited evidence on continually pretraining a large general-purpose temporal backbone for both manufacturing forecasting and fault classification. This study provides further empirical support for manufacturing-specialized foundation models through analyses of the collected manufacturing data and experiments on process forecasting and fault classification.

We collect candidate data from public industrial repositories, including the Korea AI Manufacturing Platform (KAMP) \citep{kamp}, and screen 105 datasets. Preprocessing the eligible records yields 65 contributing datasets associated with 11 manufacturing divisions of the International Standard Industrial Classification (ISIC) Rev.\,4 \citep{un_isic_rev4} and approximately 12.1 million training windows (\cref{fig:pipeline}). Using samples from the manufacturing corpus and the \pile{}, we examine where the general pretrained backbone places manufacturing windows in its embedding space and compare 10 time-series characteristics. In the embedding space, 39.64\% of manufacturing windows fall below the 10th percentile of general-reference neighborhood scores, and the characteristics that differ most are seasonal strength and excess kurtosis. These analyses motivate exposing the general pretrained backbone to manufacturing data during continual pretraining (\cref{sec:analysis}).

We develop the Manufacturing Time-Series Foundation Model (\mfm{}) through continual pretraining of MOMENT-Large \citep{goswami2024moment}, a general-purpose time-series foundation model. We also organize manufacturing evaluation datasets into 4 forecasting tasks, including 3 public tasks and 1 site case study, and 4 fault-classification tasks. The evaluation design specifies 1) forecasting targets relevant to operational decisions; 2) forecast horizons matched to operational decision time scales; and 3) action-relevant fault classes and data splits that separate operating records or chronological segments before window extraction (\cref{sec:downstream}).

We evaluate the general pretrained backbone and \mfm{} through linear probing on the 3 public forecasting and 4 fault-classification tasks: only the task-specific linear output layer is trained, while the backbone remains fixed. \mfm{} reduces the average forecasting mean-squared error (MSE) by 3.6\% and increases average classification macro-F1 from 74.1 to 77.8, a 5.0\% relative improvement. In the \sitetask{} case study at \sitecompany{}, \mfm{} with parameter-efficient fine-tuning reduces MSE from 48.88 with Multistage Net \citep{cho2024multistage} to 46.97. Multistage Net is the site's forecasting model and captures dependencies across production stages.

\Needspace{5\baselineskip}
The main contributions of this study are as follows:
\begin{enumerate}[leftmargin=*,itemsep=2pt,topsep=4pt]
  \item \textbf{Comparing manufacturing and general time series.} Analysis of general-backbone embeddings and 10 time-series characteristics identifies differences between manufacturing and general reference data, providing an empirical motivation for continual pretraining on manufacturing data.
  \item \textbf{Constructing a manufacturing pretraining corpus.} Screening 105 candidate datasets and preprocessing eligible records yields 65 contributing datasets across 11 ISIC Rev.\,4 manufacturing divisions and approximately 12.1 million training windows.
  \item \textbf{Developing a manufacturing-specialized model, \mfm{}.} Continual pretraining updates a general backbone with approximately 341 million parameters using manufacturing data for both process forecasting and fault classification.
  \item \textbf{Designing manufacturing evaluation tasks and conducting a case study.} The evaluation tasks specify operationally relevant targets, horizons, fault classes, and data splits. A \sitetask{} case study evaluates \mfm{} against the site's forecasting model.
\end{enumerate}

The remainder of the paper is organized as follows. \Cref{sec:related} reviews related work, and \cref{sec:dataset} describes the pretraining corpus, data analyses, and evaluation datasets. \Cref{sec:method} presents our model, \mfm{}, and \cref{sec:experiments} reports the experimental results. \Cref{sec:casestudy} presents the industrial case study, and \cref{sec:conclusion} concludes the paper.

\section{Related Work}
\label{sec:related}

\subsection{Task-specific machine learning models in manufacturing}
In manufacturing, task-specific machine learning models have been developed for process forecasting \citep{chen2025realtime}, quality estimation \citep{zhao2025hierarchical,bae2026temporal}, and fault diagnosis \citep{yin2012comparison,yao2023survey}. Comparative evaluations of manufacturing time-series classification report performance differences among conventional machine learning and neural network models \citep{farahani2024classification}. For forecasting, comparisons that include statistical models such as AutoARIMA alongside convolutional and Transformer-based models show that relative performance varies across datasets and forecasting horizons \citep{farahani2025forecasting}. Developing task-specific models requires representative data and application-specific training, which increase development time and cost \citep{zhao2025ifm,yao2023survey,russell2023generalization}. This study examines whether continual pretraining of a general-purpose backbone on diverse manufacturing data improves performance in both process forecasting and fault classification.

\subsection{General-purpose time-series foundation models and corpora}
\label{sec:related_corpora}
General-purpose time-series research includes architectures designed for multiple tasks and models pretrained on diverse datasets. TimesNet models temporal variations within and across periods using a common architecture for tasks including forecasting, imputation, and classification \citep{wu2023timesnet}. TimesFM, Chronos, and Moirai are pretrained across datasets and domains for forecasting \citep{das2024timesfm,ansari2024chronos,woo2024moirai}. More recently, Chronos-2 extended pretrained forecasting to multivariate and covariate-informed settings through group attention across related series \citep{ansari2025chronos2}. Multi-task models extend cross-dataset pretraining to applications beyond forecasting. MOMENT uses masked reconstruction on a heterogeneous corpus and adapts the pretrained model to multiple tasks \citep{goswami2024moment}, while UniTS uses task tokenization to support continuous prediction and discrete classification within one model \citep{gao2024units}. 

The \pile{} covers 13 domains: Healthcare, Human Body, Nature, Audio, Power, Economics, Traffic, Weather, Facilities, Web Services, Synthetic, Sensors, and Gait \citep{goswami2024moment}. The Unified Time Series Dataset (UTSD), introduced with Timer, covers 7 domains: Energy, Environment, Health, Internet of Things (IoT), Nature, Transport, and Web \citep{liu2024timer}. Neither corpus explicitly identifies manufacturing as a separate domain. We collect manufacturing and related industrial time series and quantify statistical differences between manufacturing and general reference data.

\subsection{Domain-specific foundation models}
Domain-specific foundation models use specialized data to improve performance on tasks within a target domain. FinCast reports lower average forecasting errors than general-purpose time-series foundation models in zero-shot financial forecasting \citep{zhu2025fincast}, while ECG-FM improves ECG interpretation and cardiac-function prediction over task-specific baselines when labeled data are limited \citep{mckeen2024ecgfm}. Continual pretraining provides one route to specialization by updating an existing general-purpose model using domain-relevant data. Domain-adaptive pretraining has improved downstream task performance by exposing general pretrained models to domain-relevant data \citep{gururangan2020dapt,lee2020biobert}. For time series, continual pretraining of TimesFM on financial records improves price-direction prediction relative to the general pretrained model \citep{fu2025financial}.

Industrial foundation-model research includes system-level frameworks for data infrastructure, model development, and application integration \citep{zhao2025ifm}. BearingFM and UniFault focus on vibration-based fault diagnosis using datasets originally acquired at kilohertz sampling rates, with the datasets reported in UniFault ranging from 2 to approximately 98~kHz \citep{lai2024bearingfm,eldele2025unifault}. Compact time-series models have also been developed for fed-batch processes, including Time-FLM (approximately 3.43M parameters in the default public implementation) \citep{sun2026timeflm}. MPSS is closely related to this study because the model uses industrial time series for pretrained soft sensing, or estimation of industrial quality variables \citep{tong2026mpss}. However, MPSS keeps the temporal backbone pretrained on general data fixed during industrial pretraining and trains a separate channel dynamic transformer. MPSS contains approximately 23.5M parameters, which is fewer parameters than small variants of general-purpose time-series foundation models, such as MOMENT-Small (37.9M) and Chronos-Small (46.2M) \citep{goswami2024moment,ansari2024chronos}. The present study evaluates continual pretraining on diverse manufacturing data using a substantially larger backbone with approximately 341M parameters to develop \mfm{}.

This study collects and integrates manufacturing and related industrial time series across multiple domains, including vibration measurements and process records sampled at intervals of seconds or minutes. Statistical and embedding analyses characterize differences between the collected manufacturing data and general reference data. We compare the general-purpose time-series foundation model before and after continual pretraining on this corpus to assess the benefit for process forecasting and fault classification.

\subsection{Benchmarks and evaluation protocols}
\label{sec:related_benchmarks}
Time-series foundation models such as MOMENT are evaluated on ETT, Electricity, and Traffic for forecasting and on the UCR and UEA archives for classification \citep{goswami2024moment,dau2019ucr,bagnall2018uea}. Some multivariate forecasting studies predict all observed channels and report aggregate MSE and mean absolute error (MAE) across the channel-wise predictions \citep{nie2023patchtst}. All-channel aggregate measures do not distinguish targets according to operational relevance. Long-horizon forecasting comparisons often use 96, 192, 336, and 720 prediction steps \citep{nie2023patchtst,wu2023timesnet}. Forecast horizons expressed in steps do not specify a common physical duration across datasets: 96 steps span 4 days at hourly sampling but only 8 minutes at 5-second sampling. The relevance of step-based horizons to manufacturing decisions therefore depends on the sampling interval and application.

Classification archives also have uneven domain coverage. UCR and UEA include many motion, biosignal, speech, and image-outline problems \citep{dau2019ucr,bagnall2018uea}. Multiverse expanded the UEA archive to 133 unique classification problems in 2026, but motion and biosignal data still account for more than 75\% of the expanded archive's problems \citep{middlehurst2026multiverse}. The concentration of motion and biosignal datasets limits the evidence that aggregate archive results provide about manufacturing diagnosis.

The UCR and UEA archives supply presegmented labeled sequences and dataset-specific train--test splits, fixing the classification unit before evaluation \citep{bagnall2018uea}. Archive-based evaluation does not assess how diagnostic windows are constructed from continuous operating records. When windows from the same recording are randomly assigned to training and test sets, patterns specific to that recording may appear in both sets. In bearing fault diagnosis, \citet{wheat2024leakage} show that performance changes substantially across run-to-run, day-to-day, and part-to-part splits. Classification scores therefore need to be interpreted according to whether evaluation separates windows, operating records, or physical components.

\Needspace{8\baselineskip}
\section{Dataset}
\label{sec:dataset}
\datarevisionstrue
\begingroup
\def\MFMnewcolor{black}
\color{\MFMnewcolor}
\providecommand{\MFMretained}[1]{\textcolor{black}{#1}}
\setlength{\tabcolsep}{3.3pt}
\renewcommand{\arraystretch}{1.10}
\setlength{\LTpre}{6pt}
\setlength{\LTpost}{8pt}
\emergencystretch=2em
\captionsetup{font+={color=\MFMnewcolor}}

\color{black}
\subsection{Pretraining data}
\color{\MFMnewcolor}
\label{sec:corpus}

We construct a corpus of publicly accessible time-series data from manufacturing processes, industrial equipment and related applications for training MTSFM. We first select datasets suitable for pretraining. We then apply a common preprocessing procedure to the selected time series. The processed time series are organized into fixed-length model inputs, termed windows, for training and validation. The following subsections describe data collection, dataset selection and preprocessing, followed by the manufacturing-domain composition and final corpus statistics.

\color{black}
\subsubsection{Data sources}
\color{\MFMnewcolor}
\label{sec:source}

We assembled publicly available records of manufacturing operations, industrial equipment behavior and related activities. Access to production data is constrained by confidentiality obligations, and available datasets are dispersed across repositories~\citep{fraunhofer_manufacturing_data}. Within these constraints, we sought a broad range of processes, equipment types and operating conditions by collecting data from manufacturing platforms, institutional repositories, research releases and engineering data challenges.

The Awesome Industrial Datasets catalog served as a discovery aid linking to individual data providers~\citep{awesome_industrial}. The catalog revision available on 13 October 2026 contained 189 datasets across several data modalities, including time series, images and tabular data. During collection, we used the time-series labels \emph{Yes} and \emph{Likely} to identify candidates and retrieved 84 datasets from the linked providers.

The Korea AI Manufacturing Platform (KAMP) provides public manufacturing datasets along with documentation describing the processes and variables in each dataset. We used the KAMP dataset descriptions to identify datasets containing time-ordered process measurements. We retrieved 16 such datasets covering injection molding, heat treatment, battery-pack production and surface treatment~\citep{kamp}. We also collected time series from sources focused on industrial equipment. NASA's Prognostics Data Repository provides experimental and simulated degradation data for components such as batteries, bearings and aircraft engines~\citep{nasa_pcoe_repository}. PHM challenges provide gearbox and ion mill etching records, while IMS and XJTU-SY provide bearing-vibration measurements. Bosch CNC Machining adds vibration recordings from industrial milling machines. Together, these sources provide complementary process- and equipment-level time series.

Across all sources, we collected 105 candidate datasets: 84 identified through the Awesome Industrial Datasets catalog, 16 obtained from KAMP, and 5 from other public sources. We stored the data in a common Parquet format so that the same loader could read files from all providers.

\color{black}
\subsubsection{Dataset selection}
\color{\MFMnewcolor}
\label{sec:admission}

We select datasets for pretraining by applying the 4 exclusion criteria in Table~\ref{tab:admission}. We count each separately identified collection as 1 dataset, even when it contains multiple files or time series.

First, the records must contain measurements that can be interpreted as observations over time (D1). For each channel, it must be possible to read the measurements in time order. Measurements from different pieces of equipment, production operations or tests must also be distinguishable (D2). This prevents time series from different units, operations or tests from being combined into a single window.

After the input-channel filters described in Section~\ref{sec:standardization} are applied, at least 1 usable numeric input channel must remain (D3). At least 1 retained channel sequence must also yield a full-length window (D4). Length and missingness screening are also used in the construction of LOTSA~\citep{woo2024moirai}. A dataset is included in pretraining only if preprocessing produces at least 1 valid training window.

\begin{table}[htbp]
\color{\MFMnewcolor}
\centering\small
\caption{Dataset exclusion criteria and selection outcomes. Each excluded dataset is assigned its recorded primary reason.}
\label{tab:admission}
\begin{tabularx}{\textwidth}{@{}lP{3.0cm}>{\raggedright\arraybackslash}Xr@{}}
\toprule
Code & Exclusion reason & Description & Count \\
\midrule
D1 & Non-temporal data & Records do not form a temporal sequence for the same observed unit or process. & 14 \\
D2 & Unresolved recording structure & The sequence of values within a channel or their source (equipment, production operation, or test) cannot be identified from the available files and documentation. & 3 \\
D3 & No usable input channels & No usable numeric input channel remains after filtering. & 2 \\
D4 & Insufficient length & No retained channel sequence yields a full-length window after preprocessing. & 15 \\
\midrule
\multicolumn{4}{@{}p{\linewidth}@{}}{\textbf{Selection outcome.} Of 105 candidates, 34 were excluded, 6 were held out for evaluation, and 65 were used for pretraining.} \\
\bottomrule
\end{tabularx}
\end{table}

For evaluation, 6 datasets are held out from manufacturing pretraining: Appliances Energy, Tetouan Power and Coal-Fired Boiler for forecasting; Tennessee Eastman, Turning Chatter and Hydraulic System for fault classification. No files from these 6 datasets enter the corpus. After reserving these 6 evaluation datasets and excluding 34 candidates, 65 of the 105 public datasets documented in this study remain for pretraining.

\color{black}
\subsubsection{Preprocessing}
\color{\MFMnewcolor}
\label{sec:standardise}\label{sec:standardization}

We preprocess each dataset by partitioning its records into segments and selecting the measurement channels within each segment. We begin a new segment whenever measurements switch from one physical unit to another (e.g., from one machine to another) or when a new production operation or test starts on the same unit. Within each segment, each measured variable forms a channel. Each segment is stored as a $T\times C$ array with $T$ time steps and $C$ channels, including missing values where measurements are unavailable. After handling missing values, we divide each selected channel into fixed-length windows for training and validation.

\paragraph{Data formatting and segmentation.}
Table~\ref{tab:strategies} summarizes how candidate records are converted into numeric arrays and separated into segments. Numbers stored as text are converted to numeric values, and arrays with time along columns are transposed after the time and channel axes have been identified. These operations establish the numeric format and temporal order required for subsequent processing.

We divide the time series into segments to prevent measurements from different physical units, production operations or tests from being combined in a single window. We extract windows only within each segment. We use timestamps and identifiers in the data files to determine where each segment begins and consult the dataset documentation when available. When the timestamp restarts at the beginning of each test, we use that reset to separate the tests. When a file contains measurements from multiple machines, we group them by machine identifier. In the KAMP injection molding dataset, for example, one file contained measurements from 12 machines. We used the equipment code to form a separate segment for each machine~\citep{kamp}. For repeated operations on the same equipment, a process identifier can distinguish one operation from the next. In the PHM 2018 Ion Mill Etching dataset, we used the lot ID and run number to separate successive wafer etching operations on each tool.

\begin{table}[htbp]
\color{\MFMnewcolor}
\centering\small
\caption{Data formatting and segmentation operations, with exclusion status. Operations may be combined. D indicates exclusion under the criteria in Table~\ref{tab:admission}.}
\label{tab:strategies}
\begin{tabularx}{\textwidth}{@{}lP{3.4cm}>{\raggedright\arraybackslash}X@{}}
\toprule
Code & Operation or status & Interpretation \\
\midrule
A & Direct reading & Read numeric measurement channels in their recorded temporal order. \\
A* & Text-to-number conversion & Convert numbers stored as text, such as \texttt{"12.5"}, into numeric values. \\
B & Segmentation & Separate observations by physical unit, production operation or test, using identifiers, timestamp resets or a separate identifier file aligned with the data rows. \\
T & Axis transposition & Transpose records when time is stored along columns, after identifying the time and channel axes. \\
D & Excluded & The records fail the dataset-selection criteria after the applicable formatting and segmentation operations. \\
\bottomrule
\end{tabularx}
\end{table}

\paragraph{Input-channel selection.}
We exclude time and calendar fields, row indices, identifiers, labels, inspection results, and status or alarm codes. We also exclude counters that report a running total, such as the number of items produced to date. Within each segment, we discard channels with at least 30\% missing values. After handling missing values, we remove constant channels because they contain no temporal variation, consistent with variation-based filtering in time-series pretraining~\citep{song2025tsnet}.

\paragraph{Missing-value handling.}
We handle consecutive missing values according to the length of the missing interval~\citep{mfm_khayati2020}. For a smooth time series, the error bound for linear interpolation decreases as the spacing between observations narrows~\citep{driscoll2017fnc}. We therefore use linear interpolation for short interior intervals and extend the nearest observed value for short intervals at either end of the channel. For longer intervals, we process the remaining portions separately so that no window spans the missing interval. Let $\ell$ denote the number of consecutive missing values in a channel. The rule is
\begin{equation}
\text{Missing-value handling}(\ell) =
\begin{cases}
\text{fill the missing values}, & 1 \leq \ell < 32,\\
\text{discard the missing interval}, & \ell \geq 32.
\end{cases}
\end{equation}

\paragraph{Window construction.}
\label{sec:windowing}
We use 512 time steps per window to match the input length of the general backbone~\citep{goswami2024moment}. We set the stride to 512 so that adjacent windows from the same channel share no observations, following the non-overlapping window approach used with sensor recordings~\citep{sahni2026conveca}. We discard any incomplete final window in sequences longer than 512 time steps.

Within each uninterrupted portion of a channel, we keep the windows in their original order. If there are at least 2 valid windows, we reserve the last 2\% for validation, rounding down but reserving at least 1 window. All earlier windows go to training. A portion with only 1 valid window goes to training.

\color{black}
\subsubsection{Domain composition}
\color{\MFMnewcolor}
\label{sec:coverage}

We assess the corpus by its size and the range of manufacturing activities it covers. ISIC is maintained by the United Nations and groups economic activities by the kind of production or service performed. We use Revision~4, in which manufacturing (section C) comprises 24 divisions~\citep{un_isic_rev4}.

The 65 datasets span 11 of these divisions, including food production, basic metals and electrical equipment. In Figure~\ref{fig:coverage}, each leaf gives the 2-digit code, a shortened name and the number of datasets $n$ of a division, and the 5 intermediate branches group related divisions for readability. Machinery and equipment n.e.c. has the most datasets (21). Table~\ref{tab:division-windows} gives the number of training windows in each division. We assign each dataset to a division based on the process or equipment described by its source.

\begin{figure}[htbp]
\color{\MFMnewcolor}
\centering
\includegraphics[width=0.98\textwidth]{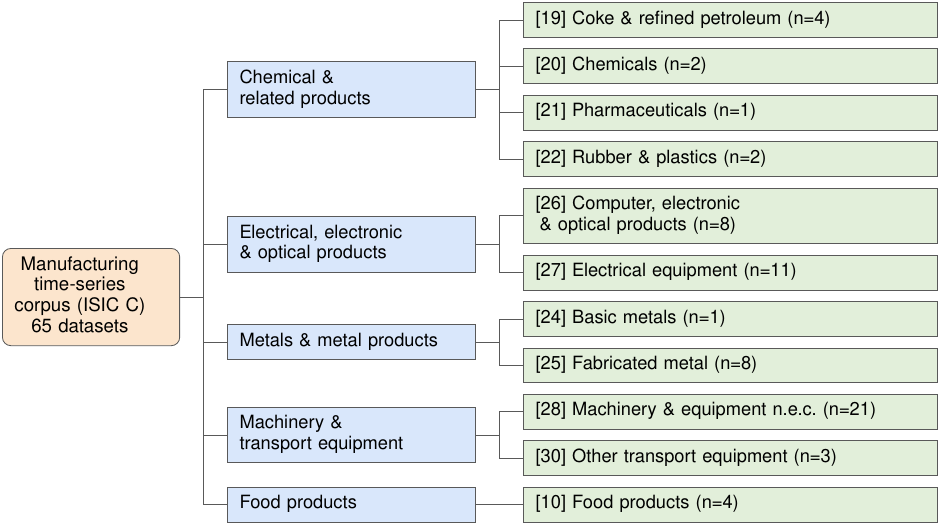}
\caption{Dataset distribution across 11 ISIC Rev.\,4 manufacturing divisions.}
\label{fig:coverage}
\end{figure}
\FloatBarrier

\color{black}
\subsubsection{Final corpus statistics}
\color{\MFMnewcolor}
\label{sec:stats}\label{sec:corpus-summary}\label{sec:stream}

The final corpus contains approximately 12.1 million training windows and 751,000 validation windows from 65 datasets (Table~\ref{tab:summary}). Windows with identical values are counted separately when they occur at different positions or in different records. Across the 65 datasets, we construct each window from a single measurement channel within a single
segment. \Cref{app:corpus} documents the resulting corpus and its construction, including dataset sources
and window counts, datasets reserved for evaluation, reasons for exclusion, and detailed preprocessing
settings.

\begin{table}[H]
\color{\MFMnewcolor}
\centering
\begin{minipage}{\textwidth}
\centering\small
\caption{Final corpus statistics. Exact counts are reported here; counts in the text are rounded for readability.}
\label{tab:summary}\label{tab:corpus-stats}\label{tab:stream}
\begin{tabularx}{\linewidth}{@{}>{\raggedright\arraybackslash}Xr@{}}
\toprule
Metric & Value \\
\midrule
Datasets used for pretraining & 65 \\
Total observations & 1,574,434,717 \\
Source-file size & 30.05 GB \\
\addlinespace[5pt]
Window length / stride & 512 / 512 time steps \\
Training windows & 12,063,332 \\
Validation windows & 750,923 \\
Validation share & 5.86\% \\
\bottomrule
\end{tabularx}
\par\smallskip
\parbox{\linewidth}{\footnotesize Total observations count the time steps in the processed records used to construct training or validation windows. Each time step counts once, regardless of the number of measured channels.}
\end{minipage}
\end{table}
\par
\endgroup

\FloatBarrier
\subsection{Manufacturing versus general time series}
\label{sec:analysis}
\label{sec:reading-gains}

General-purpose time-series foundation models are pretrained on multi-domain corpora such as the \pile{} \citep{goswami2024moment} and the Unified Time Series Dataset (UTSD) \citep{liu2024timer}, neither of which identifies manufacturing as a separate domain (\cref{sec:related_corpora}). It is therefore unclear whether manufacturing time series resemble the data on which these models are pretrained. We compare manufacturing windows with a reference sample from the \pile{}, the pretraining corpus of the general pretrained backbone, to characterize potential domain shifts relevant to continual pretraining. We refer to the windows of this reference sample as general windows. \Cref{sec:signal-chars} compares the distributions of 10 time-series characteristics and shows which properties differ most between the two kinds of time series. A difference in these characteristics alone does not show that the general backbone represents manufacturing windows differently from general windows. \Cref{sec:embedding} therefore examines where the general backbone places manufacturing windows relative to general windows in its embedding space, using the representation learned by this backbone instead of a predefined list of characteristics.

\subsubsection{Differences in time-series characteristics}
\label{sec:signal-chars}

\begin{table}[t]
  \centering
  \small
    \caption{Relative-magnitude scores $R_m$ of the Wasserstein-1 distance between manufacturing and general windows for the 10 time-series characteristics.}
  \label{tab:w1-relative-size}
  \tablesetup
  \begin{tabular*}{\linewidth}{@{\extracolsep{\fill}} l r l @{}}
    \toprule
    \hd{Characteristic} & \hd{Manufacturing vs.\ general difference, $R_m$} & \hd{Difference category} \\
    \midrule
    Seasonal strength          & 0.7265 & Large \\
    Excess kurtosis            & 0.7085 & Large \\
    \midrule
    KPSS statistic             & 0.5040 & Medium \\
    Turning-point rate         & 0.4780 & Medium \\
    Lag-1 autocorrelation      & 0.4415 & Medium \\
    Permutation entropy        & 0.3110 & Medium \\
    Increment scaling exponent & 0.3075 & Medium \\
    \midrule
    Linear unpredictability    & 0.0940 & Small \\
    Spectral entropy           & 0.0550 & Small \\
    Trend strength             & 0.0510 & Small \\
    \bottomrule
  \end{tabular*}
\end{table}

The comparison uses 597,372 manufacturing windows and 46,902 general windows. We extract complete windows of 512 observations with a stride of 512 from the training set of each source dataset and standardize each window. Approximately 5\% of these windows are selected at random without replacement from each dataset. We weight the selected windows to preserve each dataset's share of the complete training windows available for analysis. Because the windows keep the native sampling interval of each dataset, temporal lags and periods are expressed in time steps rather than in seconds or minutes. \Cref{app:distribution-comparison} details window selection, weighting and the calculation of the characteristics.

Following feature-based approaches to time-series characterization \citep{wang2006characteristic,hyndman2015unusual,kang2017visualising,lubba2019catch22,fulcher2017hctsa}, we describe each window with 10 characteristics in four aspects. Trend and seasonality are described by trend strength and seasonal strength, which measure the share of variation explained by a trend and by a repeating pattern in an STL decomposition \citep{cleveland1990stl}. Persistence is described by lag-1 autocorrelation and the increment scaling exponent, which measures how changes grow with increasing lag. Irregularity is described by the turning-point rate, permutation entropy \citep{bandt2002permutation}, spectral entropy and linear unpredictability. Permutation entropy measures the diversity of local orderings, spectral entropy measures the dispersion of power across frequencies, and linear unpredictability measures how poorly an autoregressive model predicts the window. Level and distribution are described by the KPSS statistic \citep{kwiatkowski1992kpss} for level drift and by excess kurtosis for tail heaviness.

For each characteristic, we measure the difference between the manufacturing and general distributions with the Wasserstein-1 distance (W1) \citep{vallender1974calculation}, which reflects differences in location, spread and shape. Raw W1 values depend on the scale of each characteristic and cannot be compared across characteristics. To obtain a scale-free measure, we compare the between-sample W1, computed between the manufacturing and general samples, with the within-sample W1, computed between two disjoint groups of source datasets from the same sample. In each sample, we draw 1,000 pairs of groups of 32 source datasets and compute the within-sample W1 of each pair with the same window weights. The two samples yield 2,000 within-sample W1 values for each characteristic.

The relative-magnitude score $R_m$ is the empirical cumulative distribution function of the within-sample W1 values evaluated at the between-sample W1 \citep{wasserman2004all}, as defined in \cref{eq:w1-reference-percentile}. For seasonal strength, for example, $R_m=0.7265$ means that 72.65\% of the within-sample W1 values do not exceed the between-sample W1. The score ranges from 0 to 1, and a higher score indicates a larger difference between manufacturing and general time series relative to the variation within each sample. 

For descriptive comparison, we classify the difference in each characteristic into three categories specific to this study: Small for $0 \leq R_m < 0.3$, Medium for $0.3 \leq R_m < 0.6$ and Large for $0.6 \leq R_m \leq 1$. Seven of the ten characteristics are classified as Medium or Large (\cref{tab:w1-relative-size}). Seasonal strength and excess kurtosis show Large differences. The five Medium differences cover level, persistence and irregularity. Trend strength, spectral entropy and linear unpredictability show Small differences. Relative to the variation within each sample, the two kinds of time series thus differ most in repeating patterns and tail heaviness and least in trend, spectral dispersion and linear predictability.

\subsubsection{Differences in the embedding space}
\label{sec:embedding}

\begin{figure}[htb]
  \centering
  \includegraphics[width=\linewidth]{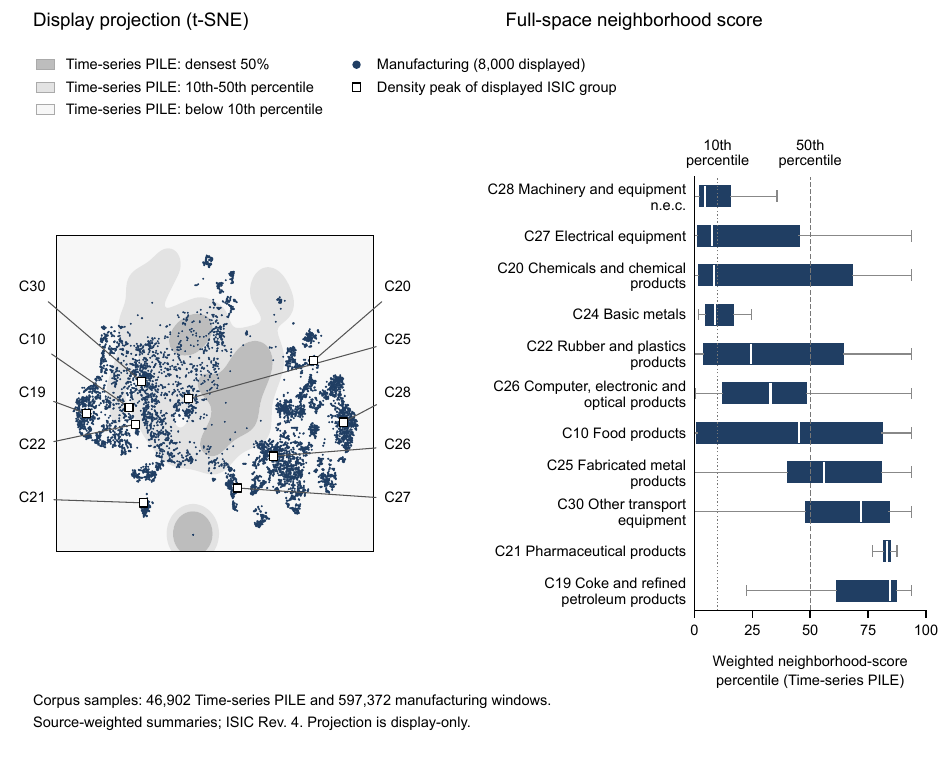}
  \caption{Manufacturing windows relative to general windows in the embedding space of the general backbone. Left: t-SNE projection of 8,000 manufacturing windows over weighted density contours of the general windows. White squares mark the density peaks of the ISIC divisions among the displayed windows; C24 has no displayed window. Right: weighted percentiles of the neighborhood scores of all sampled manufacturing windows by ISIC division. Boxes show quartiles and medians, and whiskers extend to the most extreme values within 1.5 interquartile ranges.}
  \label{fig:embedding}
\end{figure}

The embedding analysis examines whether the general backbone places manufacturing windows in regions occupied by general windows. The analysis uses the same 597,372 manufacturing windows and 46,902 general windows as \cref{sec:signal-chars}, with the same window weights (\cref{app:embedding}). Each window is embedded as the mean of the 64 final-layer patch embeddings of the general backbone, a 1,024-dimensional vector scaled to unit Euclidean norm. The embeddings of all general windows form the set $G$. For a window with embedding $z$, the neighborhood score is $s(z)=-r_{50}(z;G)$, where $r_{50}(z;G)$ is the Euclidean distance from $z$ to the 50th nearest neighbor in $G$. For a general window, $z$ itself is excluded from $G$. Each neighborhood score is converted to a weighted percentile among the scores of the general windows. A low percentile therefore means that the window lies in a region where general windows are sparse.

The t-SNE projection \citep{vandermaaten2008tsne} in \cref{fig:embedding} (left) displays 8,000 windows from each sample. \Cref{fig:embedding} (right) shows the percentiles, which are computed in the full 1,024-dimensional embedding space. If manufacturing windows were distributed like general windows, about 10\% would fall below the 10th percentile and about 50\% below the 50th percentile. Instead, with the window weights applied, 39.64\% of manufacturing windows fall below the 10th percentile and 63.15\% below the 50th percentile. Their weighted median percentile is 24.35. The median is below 50 in 7 of the 11 ISIC divisions and 50 or higher in the other 4 divisions. The general backbone therefore embeds a large share of manufacturing windows in regions where general windows are sparse. Together with the differences in time-series characteristics, this result motivates continual pretraining of the general backbone on manufacturing time series (\cref{sec:pretraining}).

\FloatBarrier
\subsection{Downstream tasks}
\label{sec:downstream}

\begin{figure*}[ht]
  \centering
  \includegraphics[width=\linewidth]{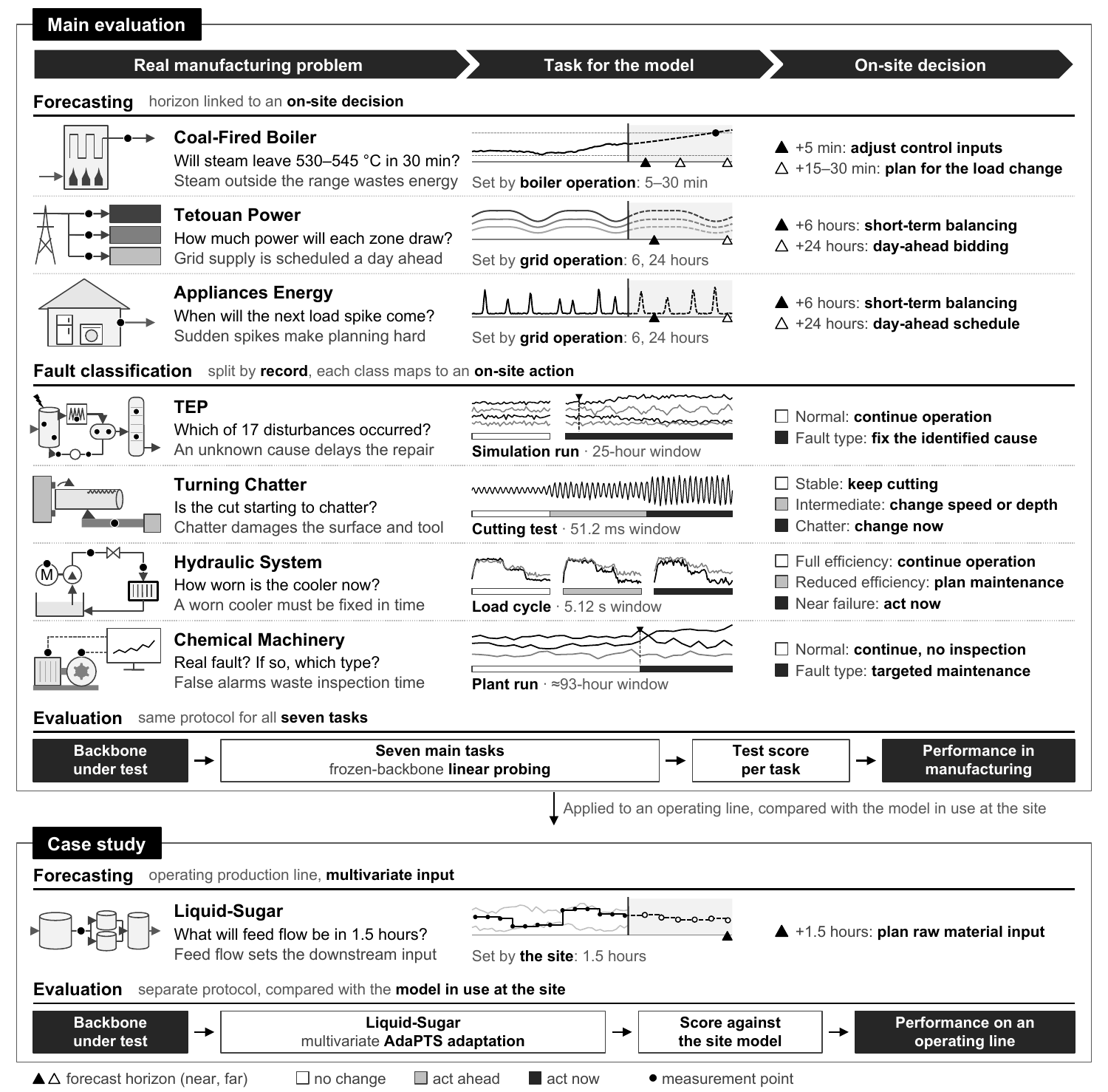}
  \caption{Overview of the downstream suite of eight tasks derived from real manufacturing workflows: seven tasks in the main evaluation and the \sitetask{} case study.}
  \label{fig:eval_platform}
\end{figure*}

Existing evaluations of time-series foundation models leave gaps for manufacturing use (\cref{sec:related_benchmarks}). Forecasting benchmarks aggregate errors over all channels and fix horizons in steps, and classification archives are concentrated in motion and biosignal data and provide presegmented sequences with fixed splits. We therefore build a downstream suite of four forecasting tasks and four fault-classification tasks in which targets, horizons, classes and data splits are set by how forecasts and diagnoses are used at a manufacturing site (\cref{fig:eval_platform}). The \sitetask{} site task is evaluated in \cref{sec:casestudy}, and the other seven tasks share one protocol with the same frozen backbone, linear probing and five random seeds (\cref{sec:setup}). The suite covers sampling intervals from 0.1\,ms to about 3 hours and forecast horizons from 5 minutes to 24 hours. It also covers fast and slow dynamics: \chemtask{} and Appliances Energy change direction often and are hard to predict with a linear model, whereas Coal-Fired Boiler and Tetouan Power vary smoothly (\cref{fig:features}).

\begin{table}[t]
  \centering
  \small
  \caption{Forecasting task configuration. Steps are the horizon divided by the sampling interval.}
  \label{tab:forecasting}
  \tablesetup
  \begin{tabular*}{\linewidth}{@{\extracolsep{\fill}} c c c c c c @{}}
    \toprule
    & & & & \multicolumn{2}{c}{\hd{Horizon}} \\
    \cmidrule(l){5-6}
    \hd{Task} & \hd{ISIC division} & \hd{Sampling} & \hd{Target} & \hd{Steps} & \hd{Time} \\
    \midrule
    Coal-Fired Boiler & Chemicals      & 5 s    & Steam temperature ($^{\circ}$C) & 60, 180, 360 & 5, 15, 30 min \\
    Tetouan Power     & Electrical equipment & 10 min & Power of each zone (kW)         & 36, 144      & 6, 24 h \\
    Appliances Energy & Electrical equipment       & 10 min & Appliance energy (Wh)           & 36, 144      & 6, 24 h \\
    \sitetask{}      & Food products         & 15 min & Saturator feed flow             & 6            & 1.5 h \\
    \bottomrule
  \end{tabular*}
\end{table}

\subsubsection{Forecasting}
\label{sec:forecasting}

Unlike long-term forecasting benchmarks, which forecast all channels over the same horizons of 96 to 720 steps \citep{nie2023patchtst,wu2021autoformer}, we forecast only the variables that operators adjust or monitor and set each horizon to the time scale of the operating decision that the forecast supports. For the \sitetask{} task, the site specified the horizon. For the three public tasks, we derived the horizons from the dynamics of the process and the decision described below for each task. The suite has four forecasting tasks in three ISIC divisions of the pretraining corpus (\cref{tab:forecasting}). Coal-Fired Boiler belongs to chemicals, \sitetask{} to food products, and Tetouan Power and Appliances Energy to electrical equipment. Each series is split in time order into training, validation and test windows in an 8:1:1 ratio.

The \textbf{Coal-Fired Boiler} task forecasts the outlet steam temperature of a coal-fired boiler at a chemical plant in Zhejiang, China, so that departures from the normal operating range (530--545\,$^{\circ}$C) can be identified in advance and operational adjustments supported. Because steam temperature responds to manipulated inputs with a delay on the order of minutes owing to the thermal inertia of the heat-transfer process \citep{liang2013control}, we set the minimum horizon with reference to a boiler predictive control study that used a 5-minute horizon \citep{zhu2023modelling}. We add horizons of 15 and 30 minutes because the steam temperature of a coal-fired boiler settles over tens of minutes after a change in heat input, such as a change in coal quality, even under closed-loop control \citep{zhu2023modelling}. As a result, the time ranges relevant to short-term control and to operation planning are evaluated together.

The \textbf{Tetouan Power} and \textbf{Appliances Energy} tasks forecast electrical power consumption. Such forecasting is also relevant to manufacturing facilities, where energy consumption prediction can inform energy-efficient operational decision-making \citep{keramati2025energy}. Tetouan Power covers three urban distribution zones, and Appliances Energy covers the domestic appliances of a single building. We place both under electrical equipment (ISIC 27), whose products include domestic appliances and apparatus for power distribution.
Power consumption forecasting commonly uses a 24-hour horizon, because the day-to-day operation of the power system requires the load to be forecast one day ahead \citep{hahn2009load}. This horizon also matches day-ahead electricity markets, where bids for each hour of the next day are submitted on the preceding day \citep{weron2014price}. We therefore use 24 hours as the primary horizon. The secondary horizon of 6 hours corresponds to short-term balancing of supply and demand within the grid.  The difference in aggregation level lets us examine robustness to both smooth system load and event-driven consumption under the same horizons.
 
The \textbf{\sitetask} task forecasts the saturator feed flow in the liquid-sugar process of \sitecompany{}. The feed flow is directly tied to the raw material input of the downstream process. The site specified the forecast horizon of 1.5 hours, the time that material takes to pass through the line. The multivariate protocol uses 48 context observations and six prediction steps. \Cref{sec:casestudy} gives the details of data selection and sequence filtering for the \sitetask{} case study. 

\subsubsection{Classification}
\label{sec:classification}

We construct four manufacturing classification tasks that diagnose different levels of a production system. TEP targets process-level faults in which many process variables are coupled. Turning Chatter targets dynamic instability in cutting, and Hydraulic System targets the degradation of a hydraulic component. These three tasks come from simulation or test rigs. \chemtask{} adds fault records from rotating equipment in an operating plant. The tasks also differ in measured physical quantities, channel configuration, and observation time scale, with sampling ranging from 10 kHz to about one observation every 3 hours. The tasks fall under three ISIC divisions of the pretraining corpus (\cref{tab:classification}).

As with the forecast horizons, two design choices of the classification tasks follow from how a diagnosis model is used on site. The first choice is the evaluation unit. A record is a simulation run in TEP, a labeled segment of a cutting test in Turning Chatter, a 60-second load cycle in Hydraulic System and an episode of a machine log in \chemtask{}. Windows cut from one record are consecutive parts of the same recording and share its operating conditions, such as the cutting parameters of a cutting test or the machine being monitored. If windows of one record are randomly assigned to both the training and test sets, a model can identify the class from these record-specific conditions rather than from the fault pattern, and the test score overestimates performance on a new record \citep{wheat2024leakage}. A diagnosis model on site, in contrast, classifies records collected after training. We therefore assign all windows of a record to only one of the training, validation and test sets, so that the test score measures performance on records unseen in training (\cref{sec:related_benchmarks}). The fault episodes of \chemtask{} are the only exception, as described for that task below.

The second choice is the class set. Separating two classes adds no value on site if both classes lead to the same action, and a class that mixes states requiring different actions can lead to the wrong action even when the prediction is correct. A diagnosis result is therefore useful on site only when each class corresponds to one distinct action. We construct the four tasks from datasets whose classes meet this condition (\cref{fig:eval_platform}), and the description of each task below states the action that each class calls for. 

\begin{table}[t]
  \centering
  \small
  \caption{Classification task configuration.}
  \label{tab:classification}
  \tablesetup
  \begin{tabular*}{\linewidth}{@{\extracolsep{\fill}} c c c c c c c @{}}
    \toprule
    & & & & & \multicolumn{2}{c}{\hd{Window}} \\
    \cmidrule(l){6-7}
    \hd{Task} & \hd{ISIC division} & \hd{Source} & \hd{Sampling} & \hd{Classes} & \hd{Steps} & \hd{Time} \\
    \midrule
    TEP              & Chemicals                    & Simulation & 3 min        & 18 & 500 & 25 h \\
    Turning Chatter  & Fabricated metal             & Laboratory & 10 kHz       & 3  & 512 & 51.2 ms \\
    Hydraulic System & Machinery \& equipment n.e.c. & Test rig   & 100 Hz       & 3  & 512 & 5.12 s \\
    \chemtask{} & Machinery \& equipment n.e.c. & Real plant & $\approx$3 h & 5  & 32  & $\approx$93 h \\
    \bottomrule
  \end{tabular*}
\end{table}

The \textbf{TEP (Tennessee Eastman Process)} task requires the model to identify the fault type from multivariate process signals generated by the Tennessee Eastman Process simulator \citep{downs1993plantwide}. The simulator is a standard benchmark for fault diagnosis in chemical processes. We use the dataset of \citet{rieth2017tep}, which provides 500 independent runs for normal operation and for each of 20 faults. The faults are disturbances with different causes, so the goal of diagnosis is to identify the fault type rather than the presence of a fault \citep{chiang2001fault}. The normal class means that operation continues, and each fault class tells operators which cause to fix. Following common practice, we exclude faults 3, 9 and 15, for which earlier studies report no observable change in the mean, variance or higher-order statistics of the measured variables \citep{chiang2001fault,yin2012comparison}. Each run forms one window, so training and evaluation are split at the run level. Evaluation uses a segment of the same length as a training run, starting one hour before fault injection.
 
The \textbf{Turning Chatter} task requires the model to identify the chatter state from a single accelerometer attached to the tool during turning. Chatter is a self-excited vibration between the tool and the workpiece. This common machining problem degrades surface quality, can break the tool, and requires an immediate change of cutting conditions \citep{quintana2011chatter}. The data come from 101 cutting experiments that vary tool overhang length, spindle speed, and depth of cut \citep{yesilli2022topological,yesilli2020transfer}. The experimenters labeled each state by inspecting the cut surface and the signal, and files with ambiguous labels were excluded. The stable class means that cutting continues, and the chatter class calls for the immediate change of cutting conditions described above. Intermediate chatter is kept as a separate class because operators can still change the spindle speed or depth of cut at this stage, before the surface and the tool are damaged. 

The \textbf{Hydraulic System} task requires the model to identify the degradation stage of the cooler from the pressure and motor power signals of a hydraulic test rig. 
The data were collected on the ZeMA test rig \citep{helwig2015condition} over 2,205 repetitions of a 60-second constant load cycle. 
The three labels are determined from the per-cycle cooling efficiency and correspond to continued operation, maintenance planning, and immediate action.
Because the cooling efficiency is computed from temperature sensors, we exclude the temperature channels from the input. 
The task therefore tests whether cooler degradation can be identified from pressure and power signals alone.
 
The \textbf{\chemtask} task requires the model to identify the fault type of rotating equipment in an operating plant of \chemcompany{}. The online monitoring system logs nine machines in four process units about every 3 hours, and the records span 2021 to 2025. Each observation consists of 50 indicators that the system computes from velocity, acceleration and envelope signals in the time and frequency domains. The task has one normal class and four fault types. The normal class means that no inspection is needed, and each fault class directs maintenance to the identified fault type. In the log of each machine, an episode is a continuous interval in which the label stays the same, so an episode spans many consecutive observations rather than a single sample. The nine normal episodes, one per machine, are randomly assigned whole to the splits: five to training, two to validation and two to test. Faults are rare in an operating plant, and each of the four fault types is recorded in only one or two episodes, on five machines in total. Assigning whole fault episodes to splits would therefore leave some fault types missing from at least one split. Each fault episode is instead divided chronologically into training, validation and test parts in a 60/20/20 ratio, and windows of 32 observations, about 93 hours, are extracted within each part.
\FloatBarrier

\FloatBarrier
\datarevisionsfalse
\section{MTSFM: A Manufacturing Time-Series Foundation Model}
\label{sec:method}

\subsection{Model overview and input format}
\label{sec:design}
\mfm{} is a manufacturing time-series foundation model that supports process forecasting and fault classification (\cref{fig:pipeline}). We develop \mfm{} through continual pretraining of a general pretrained backbone on the unlabeled manufacturing corpus. Continual pretraining exposes the backbone to manufacturing time series while retaining the architecture and masked-reconstruction objective of the pretrained model.

An input window is represented by $X^{\mathrm{win}}\in\mathbb{R}^{T\times C}$, where $T$ is the number of time steps and $C$ is the number of input channels. Each column contains observations of one measured or derived variable. Continual pretraining uses windows with $C=1$ and $T=512$. A validity mask $m_t$ is 1 at non-padded positions and 0 at padded positions. A separate observation mask $a_t$ is 0 at randomly masked reconstruction targets and 1 elsewhere; no random reconstruction mask is applied during downstream evaluation.

\subsection{\mfm{} backbone}
\label{sec:backbone}
We initialize the \mfm{} backbone from the publicly available MOMENT-Large weights \citep{goswami2024moment}. The MOMENT-Large implementation used here contains approximately 341 million parameters. The model's available pretrained weights, model scale, and masked-reconstruction objective allow continual pretraining on unlabeled manufacturing data while supporting both forecasting and classification. The backbone architecture combines reversible instance normalization (RevIN) \citep{kim2022revin}, patch embedding, and a T5 encoder \citep{raffel2020t5}. The general backbone is the backbone pretrained on the \pile{}, whereas \mfm{} is the model after continual pretraining on manufacturing data.

For each input window, RevIN centers and scales each channel using the channel mean and standard deviation. The RevIN statistics are computed from positions for which $m_ta_t=1$, excluding padding and masked targets during pretraining. With $x_{t,c}=X^{\mathrm{win}}_{t,c}$, channel mean $\mu_c$, and normalization scale $s_c$ equal to the channel standard deviation plus a small positive constant for numerical stability, normalization and the corresponding inverse transformation are
\[
  \widetilde{x}_{t,c}=\frac{x_{t,c}-\mu_c}{s_c},
  \qquad
  x_{t,c}=s_c\widetilde{x}_{t,c}+\mu_c.
\]
The normalized sequence is divided into non-overlapping patches of length $p=8$. A shared linear projection converts each patch into a vector of $d=1{,}024$ numerical values, called a patch embedding. The same projection is applied to every patch, and sinusoidal positional encodings indicate patch order. The number of patches is denoted by $P$, so a 512-step window produces $P=64$ patch embeddings. During masked-reconstruction pretraining, selected patches are represented by a learnable mask embedding.

The patch embeddings are processed by 24 T5 encoder layers with 16 attention heads per layer. Each layer combines multi-head self-attention and a feed-forward network with residual connections and layer normalization. Self-attention integrates information from different patches within each channel. The backbone processes each channel independently using the same parameters. For channel $c$, the backbone computation is written as
\begin{equation}
  Z_c=E_{\theta}(X^{\mathrm{win}}_{:,c};m,a)\in\mathbb{R}^{P\times d},
  \qquad Z\in\mathbb{R}^{C\times P\times d},
  \label{eq:encoder-representation}
\end{equation}
where $X^{\mathrm{win}}_{:,c}$ contains all time steps of channel $c$, and $m$ and $a$ are the channel's validity and observation masks. The function $E_{\theta}$ denotes the backbone computation: normalization, patch embedding, and Transformer processing. The backbone parameters, denoted by $\theta$, are updated during continual pretraining. Each row of $Z_c$ is the $d$-dimensional output for one patch and incorporates information from other patches in the same channel. The array $Z$ combines the channel outputs along channel, patch, and embedding-coordinate axes. The channel-independent computation allows the same backbone to process datasets with different numbers of variables.

For masked reconstruction, a linear reconstruction layer maps each contextual patch embedding to $p$ reconstructed values. The inverse RevIN transformation then uses the stored $\mu_c$ and $s_c$ to restore the reconstructed sequence to the scale of the model input. The model-input scale is distinct from the intermediate, window-normalized space.

\subsection{Continual pretraining}
\label{sec:pretraining}
We train on the approximately 12.1 million manufacturing and related industrial windows described in Section~\ref{sec:corpus}. We shuffle these windows uniformly each epoch, with no dataset-specific weights or caps. The training batches contain only windows from this corpus, with no replay from the \pile{}.

For each window $x$, we mask patches at a ratio of 0.3 and reconstruct the values at the masked positions. The validity mask $m_t$ identifies non-padded positions, including values filled during preprocessing. Let $\mathcal{M}$ contain the positions covered by the randomly masked patches. Reconstruction targets are selected only from fully valid patches, so every position in $\mathcal{M}$ has $m_t=1$. With $\hat{x}_t$ denoting the reconstructed value, the masked reconstruction loss for the window is
\begin{equation}
  \mathcal{L}_{\mathrm{pre}}
  =\frac{1}{|\mathcal{M}|}
   \sum_{t\in\mathcal{M}}
   (x_t-\hat{x}_t)^2.
  \label{eq:manufacturing-pretraining}
\end{equation}
Padded positions are excluded from both target selection and the loss. The masked-reconstruction objective trains \mfm{} to reconstruct masked values from the temporal context of manufacturing records, exposing the backbone to the persistence, periodicity, and irregularity of manufacturing time series.

We use a peak learning rate of $10^{-5}$, one-tenth of the $10^{-4}$ initial rate reported for MOMENT pretraining, while retaining the batch size of 2,048 reported for MOMENT \citep{goswami2024moment}. The reduced peak rate is intended to limit changes to pretrained parameters during adaptation. The learning-rate choice is informed by evidence that learning-rate selection affects the balance between adaptation and retention in continual pretraining of language models \citep{ibrahim2024continual}.

Training uses AdamW \citep{loshchilov2019adamw} with a 2\% linear warm-up, cosine decay to $3\times10^{-6}$, weight decay 0.01, and gradient clipping at 1.0. We train for 2 epochs using bfloat16 mixed precision and discard the incomplete final batch of each epoch. At 2,048 windows per batch, this gives 5,890 optimization steps per epoch and approximately 24.1 million window presentations over both epochs. We use the validation windows only to monitor reconstruction loss. Training runs for the full 2 epochs without early stopping or validation-based checkpoint selection.

\subsection{Downstream adaptation}
\label{sec:adaptation}
For the 7 tasks in the main evaluation, we apply both the general backbone and \mfm{} through linear probing, where only a task-specific linear output layer is trained, while the backbone parameters including the patch-embedding parameters remain fixed. The task-specific output layer, referred to as the linear probe, is randomly initialized and uses a dropout rate of 0.1 during training. Backbone outputs are computed once per task and reused during probe training. We denote the forecasting horizon by $H$ and the number of classes by $K$.

\paragraph{Forecasting.}
For public forecasting tasks, each model takes the target variable's past 512 observations, giving $C=1$ and $P=64$. The forecasting linear probe maps the backbone output to the next $H$ target values,
\begin{equation}
  \hat{\mathbf{y}}
  =W_{\mathrm{fc}}\operatorname{vec}(Z_1)
   +b_{\mathrm{fc}}\in\mathbb{R}^{H},
  \label{eq:forecast-decoder}
\end{equation}
where $\operatorname{vec}(Z_1)$ reshapes the $P$ patch outputs into a $Pd$-dimensional vector, and $W_{\mathrm{fc}}\in\mathbb{R}^{H\times Pd}$ and $b_{\mathrm{fc}}\in\mathbb{R}^{H}$ are learned parameters. The forecasting probe is trained by minimizing the MSE between predictions and the observed $H$-step target sequence. Forecasting targets, horizons, and data splits are specified in \cref{sec:forecasting}; evaluation metrics use training-split standardization as described in \cref{sec:setup}.

\paragraph{Classification.}
For classification, the task windows have the dataset-specific lengths in \cref{tab:classification}, including 500 time steps for TEP and 32 for \chemtask{}. The model averages the $P$ patch outputs within each channel, concatenates the channel averages, and maps the result to $K$ unnormalized class scores (logits) through the classification linear probe,
\begin{equation}
  \begin{aligned}
    \bar{z}_c&=\frac{1}{P}\sum_{j=1}^{P}Z_{c,j,:}\in\mathbb{R}^{d},
    &q&=[\bar{z}_1;\ldots;\bar{z}_C]\in\mathbb{R}^{Cd},\\
    \ell&=W_{\mathrm{cls}}q+b_{\mathrm{cls}}\in\mathbb{R}^{K},
    &W_{\mathrm{cls}}&\in\mathbb{R}^{K\times Cd}.
  \end{aligned}
  \label{eq:classification-decoder}
\end{equation}
Here $b_{\mathrm{cls}}\in\mathbb{R}^{K}$ is the learned bias. The softmax function converts the class scores $\ell$ to class probabilities, and the classification probe is trained using cross-entropy loss with the window labels as targets. The linear probe receives no additional time-series statistics. The task-specific labels and window construction are described in \cref{sec:classification}.

\paragraph{Site-specific fine-tuning.}
In the \sitetask{} case study, the general backbone and \mfm{} are adapted for multivariate forecasting with AdaPTS \citep{benechehab2025adapts}. The AdaPTS adapter maps the measured variables into latent channels, applies the channel-independent foundation model, and maps the forecasts back to the target space. The channel mapping enables forecasts to use coupled process variables rather than only the history of the target variable. The case study evaluates AdaPTS-based fine-tuning separately from the main linear-probing experiments (\cref{sec:casestudy}).

\FloatBarrier
\section{Experiments}
\label{sec:experiments}

This section tests whether manufacturing pretraining improves the frozen representation on which downstream linear probes are trained. \Cref{sec:setup} specifies the protocol, \cref{sec:results-fc,sec:results-cls} report the forecasting and fault-classification results, and \cref{sec:sensitivity} examines their sensitivity to the linear-probe hyperparameters.

\providecommand{\meansd}[2]{#1\,{\scriptsize$\pm$#2}}
\providecommand{\meansdbf}[2]{\textbf{#1}\,{\scriptsize$\pm$#2}}
\providecommand{\meansdsplit}[2]{#1 & {\scriptsize$\pm$#2}}
\providecommand{\meansdsplitbf}[2]{\textbf{#1} & {\scriptsize$\pm$#2}}

\subsection{Experimental setup}
\label{sec:setup}

\paragraph{Backbone and baseline.}
\mfm{} is initialized from the released MOMENT-Large weights \citep{goswami2024moment} and is then continually pretrained on the manufacturing corpus (\cref{sec:pretraining}). The released MOMENT-Large model without this continual pretraining serves as the baseline, the general backbone (General in the tables and figures). MOMENT-Large was selected because it is pretrained by masked reconstruction, which allows continual pretraining on unlabeled manufacturing data, and because it supports both forecasting and classification. The architecture and input format of both models follow \cref{sec:backbone}. The general backbone was pretrained on the \pile{}, from which the general sample in \cref{sec:analysis} is drawn.

\paragraph{Comparison protocol.}
The general backbone and \mfm{} are both frozen during downstream training. Within each task, the linear probe, hyperparameter search space, tuning procedure, data splits and five random seeds are identical (\cref{sec:adaptation}). Because the two settings differ only in the backbone weights, we can attribute any difference in downstream performance to the representations that \mfm{} learned through continual pretraining on the manufacturing corpus.

\paragraph{Training settings.}
Downstream training uses linear probing: only a task-specific linear output layer, the linear probe (\cref{sec:adaptation}), is trained on frozen backbone embeddings computed once per task. \Cref{tab:hp} in \cref{app:hp} lists the training settings and the hyperparameter search space. For each backbone, the learning rate and batch size are tuned by grid search on the validation set, separately for each task and forecasting horizon, and the best configuration is evaluated on the test set. Reported results are averaged over five random seeds. The result tables give means $\pm$ standard deviations, and bold marks the better backbone of each pair. Forecasting series are split chronologically (\cref{sec:forecasting}), and classification data are split by record (\cref{sec:classification}). Embeddings are stored in half precision, and the linear probes are trained with 16-bit mixed precision on one NVIDIA H200 NVL GPU using PyTorch 2.13 and \texttt{momentfm} 0.1.4.

\paragraph{Evaluation metrics.}
Forecasting accuracy is measured by MSE and MAE over all $N$ test windows and $H$ forecast steps,
\begin{equation}
  \mathrm{MSE}=\frac{1}{NH}\sum_{i=1}^{N}\sum_{h=1}^{H}\bigl(y_{i,h}-\hat{y}_{i,h}\bigr)^{2},\qquad
  \mathrm{MAE}=\frac{1}{NH}\sum_{i=1}^{N}\sum_{h=1}^{H}\bigl|y_{i,h}-\hat{y}_{i,h}\bigr|,
  \label{eq:mse-mae}
\end{equation}
where $y_{i,h}$ and $\hat{y}_{i,h}$ are the observed and forecast values $h$ steps ahead in window $i$. Both metrics are computed on targets standardized with training-split statistics, which places the public tasks on a common scale. For Tetouan Power, the errors are averaged over the three zones. The relative change from the general backbone to \mfm{} is $(\mathrm{MSE}_{\text{\mfm{}}}-\mathrm{MSE}_{\text{General}})/\mathrm{MSE}_{\text{General}}$, and likewise for MAE, so a negative value means that \mfm{} has a lower error than the general backbone. For a single target series, the relative change is the same in standardized and original units.

Classification is evaluated mainly by macro-F1, the unweighted mean of the per-class F1 scores,
\begin{equation}
  \mathrm{F1}_{k}=\frac{2\,\mathrm{P}_{k}\mathrm{R}_{k}}{\mathrm{P}_{k}+\mathrm{R}_{k}},\qquad
  \text{macro-F1}=\frac{1}{K}\sum_{k=1}^{K}\mathrm{F1}_{k},
  \label{eq:macro-f1}
\end{equation}
where $\mathrm{P}_{k}$ and $\mathrm{R}_{k}$ are the precision and recall of class $k$ among $K$ classes. Because every class receives equal weight, macro-F1 is not dominated by normal operation, which forms the majority of the \chemtask{} records. We also report the areas under the receiver operating characteristic curve (AUC-ROC) and the precision--recall curve (AUC-PR). Both metrics are computed one-versus-rest from the predicted class probabilities and averaged over classes,
\begin{equation}
  \text{AUC-ROC}=\frac{1}{K}\sum_{k=1}^{K}\mathrm{AUC}_{k},\qquad
  \text{AUC-PR}=\frac{1}{K}\sum_{k=1}^{K}\mathrm{AP}_{k},
  \label{eq:auc}
\end{equation}
where $\mathrm{AUC}_{k}$ and $\mathrm{AP}_{k}$ are the area under the receiver operating characteristic curve and the average precision of class $k$ against the other classes.

\paragraph{Aggregation.}
For forecasting, we average MSE over each task's horizons, compute the relative reduction from the general backbone to \mfm{}, and average the three task-level reductions with equal weights, so that no single task dominates the summary. MAE is summarized in the same way, and \cref{tab:fc-results} gives the horizon-averaged errors of each task with their relative change in parentheses. For classification, each metric is averaged over the four tasks without weighting, and the relative improvement of \mfm{} over the general backbone is reported for these averages. The \sitetask{} task is reported separately under its multivariate site protocol.

\paragraph{Multivariate site implementation.}
For the \sitetask{} task, both the general backbone and \mfm{} use the AdaPTS adapter \citep{benechehab2025adapts}, which projects the input channels into a latent space processed by the channel-independent backbone. Thus, the paired site comparison is MOMENT-Large with AdaPTS before and after manufacturing pretraining. Site inputs, reference models and evaluation conditions are described in \cref{sec:casestudy}.

\begin{table}[tb]
  \centering
  \small
  \caption{Test MSE and MAE on the forecasting tasks, mean $\pm$ s.d. over five random seeds (standardized targets).}
  \label{tab:fc-results}
  \tablesetup
  \begin{tabular*}{\linewidth}{@{\extracolsep{\fill}} l r r *{4}{r@{\extracolsep{0pt}\hspace{0.25em}}l@{\extracolsep{\fill}}} @{}}
    \toprule
    & \multicolumn{2}{c}{\hd{Horizon}} & \multicolumn{4}{c}{\hd{MSE}} & \multicolumn{4}{c}{\hd{MAE}} \\
    \cmidrule(lr){2-3}\cmidrule(lr){4-7}\cmidrule(l){8-11}
    \hd{Task} & \hd{Steps} & \hd{Time} & \multicolumn{2}{c}{\hd{General}} & \multicolumn{2}{c}{\hd{\mfm{}}} & \multicolumn{2}{c}{\hd{General}} & \multicolumn{2}{c}{\hd{\mfm{}}} \\
    \midrule
    Coal-Fired Boiler & 60  & 5 min  & \meansdsplit{0.0886}{0.0009} & \meansdsplitbf{0.0759}{0.0007} & \meansdsplit{0.1898}{0.0015} & \meansdsplitbf{0.1752}{0.0004} \\
                      & 180 & 15 min & \meansdsplit{0.4164}{0.0021} & \meansdsplitbf{0.3961}{0.0003} & \meansdsplit{0.4645}{0.0069} & \meansdsplitbf{0.4460}{0.0013} \\
                      & 360 & 30 min & \meansdsplit{0.5085}{0.0004} & \meansdsplitbf{0.5034}{0.0012} & \meansdsplit{0.5407}{0.0011} & \meansdsplitbf{0.5393}{0.0017} \\
    \cmidrule(l){2-11}
                      & \multicolumn{2}{l}{Average} & 0.3378 & & \textbf{0.3251} & {\scriptsize($-$3.8\%)} & 0.3984 & & \textbf{0.3868} & {\scriptsize($-$2.9\%)} \\
    \midrule
    Appliances Energy & 36  & 6 h       & \meansdsplit{0.6517}{0.0015} & \meansdsplitbf{0.6406}{0.0023} & \meansdsplit{0.4263}{0.0011} & \meansdsplitbf{0.4134}{0.0024} \\
                      & 144 & 24 h      & \meansdsplit{0.6663}{0.0013} & \meansdsplitbf{0.6593}{0.0012} & \meansdsplit{0.4269}{0.0010} & \meansdsplitbf{0.4196}{0.0030} \\
    \cmidrule(l){2-11}
                      & \multicolumn{2}{l}{Average} & 0.6590 & & \textbf{0.6499} & {\scriptsize($-$1.4\%)} & 0.4266 & & \textbf{0.4165} & {\scriptsize($-$2.4\%)} \\
    \midrule
    Tetouan Power     & 36  & 6 h       & \meansdsplit{0.0290}{0.0003} & \meansdsplitbf{0.0259}{0.0010} & \meansdsplit{0.1252}{0.0014} & \meansdsplitbf{0.1187}{0.0021} \\
                      & 144 & 24 h      & \meansdsplit{0.0419}{0.0001} & \meansdsplitbf{0.0409}{0.0011} & \meansdsplit{0.1453}{0.0005} & \meansdsplitbf{0.1429}{0.0033} \\
    \cmidrule(l){2-11}
                      & \multicolumn{2}{l}{Average} & 0.0354 & & \textbf{0.0334} & {\scriptsize($-$5.7\%)} & 0.1352 & & \textbf{0.1308} & {\scriptsize($-$3.3\%)} \\
    \bottomrule
  \end{tabular*}
\end{table}

\subsection{Public forecasting}
\label{sec:results-fc}
\mfm{} reduced both MSE and MAE at every horizon of all three tasks (\cref{tab:fc-results}). With the tasks weighted equally, MSE decreased by 3.6\% and MAE by 2.9\% on average. The horizon-averaged MSE decreased by 3.8\%, 1.4\% and 5.7\% on Coal-Fired Boiler, Appliances Energy and Tetouan Power, respectively.

The gain appeared at every horizon and was largest at the shortest horizon of each task. MSE decreased by 14.4\% at the 5-minute horizon of Coal-Fired Boiler and by 10.6\% at the 6-hour horizon of Tetouan Power, whereas the reduction at the longest horizon of each task ranged from 1.0\% to 2.3\%.

\subsection{Fault classification}
\label{sec:results-cls}

\begin{table}[tb]
  \centering
  \small
  \caption{Test macro-F1, AUC-ROC and AUC-PR on the fault-classification tasks, mean $\pm$ s.d. over five random seeds.}
  \label{tab:cls-results}
  \tablesetup
  \begin{tabular*}{\linewidth}{@{\extracolsep{\fill}} l *{6}{r@{\extracolsep{0pt}\hspace{0.25em}}l@{\extracolsep{\fill}}} @{}}
    \toprule
    & \multicolumn{4}{c}{\hd{Macro-F1}} & \multicolumn{4}{c}{\hd{AUC-ROC}} & \multicolumn{4}{c}{\hd{AUC-PR}} \\
    \cmidrule(lr){2-5}\cmidrule(lr){6-9}\cmidrule(l){10-13}
    \hd{Task} & \multicolumn{2}{c}{\hd{General}} & \multicolumn{2}{c}{\hd{\mfm{}}} & \multicolumn{2}{c}{\hd{General}} & \multicolumn{2}{c}{\hd{\mfm{}}} & \multicolumn{2}{c}{\hd{General}} & \multicolumn{2}{c}{\hd{\mfm{}}} \\
    \midrule
    TEP & \meansdsplit{99.9}{0.0} & \meansdsplit{99.9}{0.0} & \meansdsplit{100.0}{0.0} & \meansdsplit{100.0}{0.0} & \meansdsplit{100.0}{0.0} & \meansdsplit{100.0}{0.0} \\
    Turning Chatter & \meansdsplit{59.8}{6.2} & \meansdsplitbf{64.9}{8.0} & \meansdsplit{82.3}{9.6} & \meansdsplitbf{84.0}{11.0} & \meansdsplit{61.8}{8.3} & \meansdsplitbf{65.8}{10.2} \\
    Hydraulic System & \meansdsplit{97.8}{0.6} & \meansdsplitbf{98.8}{0.2} & \meansdsplit{99.8}{0.1} & \meansdsplitbf{99.9}{0.0} & \meansdsplit{99.5}{0.2} & \meansdsplitbf{99.9}{0.1} \\
    \chemtask{} & \meansdsplit{38.9}{6.4} & \meansdsplitbf{47.6}{6.7} & \meansdsplit{77.0}{2.7} & \meansdsplitbf{79.6}{2.7} & \meansdsplit{42.2}{3.6} & \meansdsplitbf{56.4}{5.4} \\
    \midrule
    \textbf{Task average} & 74.1 & & \textbf{77.8} & {\scriptsize(+5.0\%)} & 89.8 & & \textbf{90.9} & {\scriptsize(+1.2\%)} & 75.9 & & \textbf{80.5} & {\scriptsize(+6.1\%)} \\
    \bottomrule
  \end{tabular*}
\end{table}

\mfm{} increased the macro-F1 averaged over the four tasks from 74.1 to 77.8 (\cref{tab:cls-results}), a gain of 3.7 points (5.0\%). On \chemtask{}, macro-F1 rose from 38.9 to 47.6, and on Turning Chatter from 59.8 to 64.9. On Hydraulic System, on which the general backbone was already near the ceiling, macro-F1 increased from 97.8 to 98.8, and both backbones classified TEP almost perfectly. A linear probe can use only the information that the frozen embeddings already contain, so the gains indicate that continual pretraining made fault-relevant information more accessible in the embeddings of \mfm{}.

The \chemtask{} result bears most directly on plant operation, because \chemtask{} is the only classification task recorded in an operating plant. Normal operation dominates these records, and AUC-PR reflects false alarms more directly than AUC-ROC when a class is rare. On \chemtask{}, AUC-PR rose from 42.2 to 56.4, a higher average precision over the classes. If this gain carries over to the recall level required on site, fewer false alarms could reduce unnecessary inspections and alarm fatigue among maintenance staff.

\subsection{Sensitivity to linear-probe hyperparameters}
\label{sec:sensitivity}

\begin{figure}[htb]
  \centering
  \includegraphics[width=\linewidth]{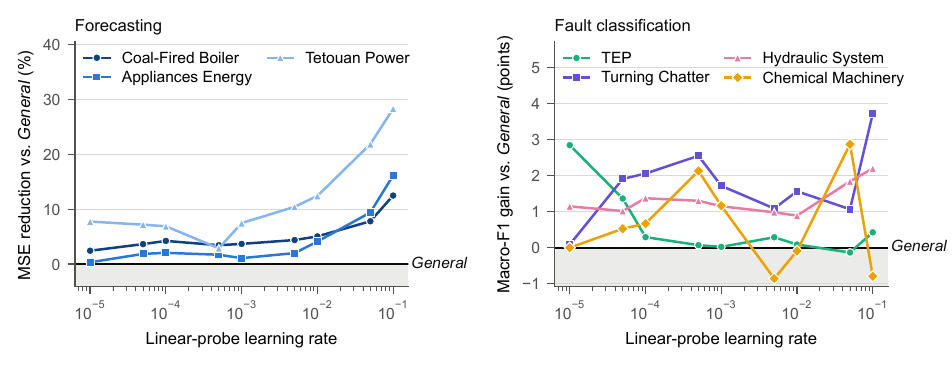}
  \caption{Robustness of the \mfm{} improvement to the linear-probe learning rate.}
  \label{fig:hp-sensitivity}
\end{figure}

The advantage of \mfm{} in \cref{sec:results-fc,sec:results-cls} held for almost every linear-probe configuration in the search grid. With identical linear-probe hyperparameters for both backbones at every configuration of the search grid, \mfm{} had the lower test MSE at 125 of the 126 forecasting configurations and the higher macro-F1 in 61 of the 72 classification configurations. A site can therefore expect an improvement from replacing the backbone without retuning the existing linear-probe settings, which matters particularly where no machine-learning specialists are available to run a hyperparameter search. \Cref{fig:hp-sensitivity} shows the relative MSE reduction for each forecasting task and the macro-F1 gain for each classification task. The MSE of each forecasting task is averaged over the horizons of the task, and both measures are averaged over batch sizes and seeds. The line at zero represents the general backbone, so points above the line favor \mfm{}, and the shaded band marks the range in which the general backbone is better. The median over the learning rates ranged from 2.0\% to 7.7\% across the forecasting tasks and from 0.3 to 1.7 points across the classification tasks.

\FloatBarrier
\section{Case Study: \sitetask{} Feed-Flow Forecasting}
\label{sec:casestudy}

We evaluate \mfm{} on an operating production line of \sitecompany{} that converts raw sugar into liquid sugar. The site already forecasts this line with Multistage Net \citep{cho2024multistage}, a process-specific model designed for its multistage structure, which serves as the principal reference. The case examines whether a shared manufacturing foundation model, adapted with few trainable parameters, can match a model built for this line on the site's own data.

\subsection{Setup}
\label{sec:casestudy-setup}

\begin{figure}[htbp]
    \centering
    \includegraphics[width=1\linewidth]{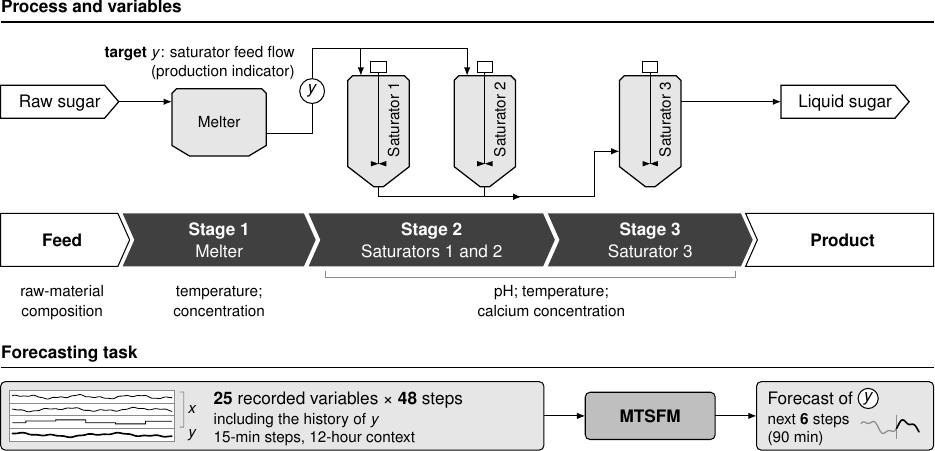}
    \caption{Liquid-sugar process and forecasting task.}
    \label{fig:liquid-sugar-process}
\end{figure}

\paragraph{Process and target.}
The line converts raw sugar into liquid sugar in three stages (\cref{fig:liquid-sugar-process}). A melter dissolves the raw sugar into a concentrated melt, two parallel saturators purify the melt by carbonatation with CO$_2$ gas and lime, and a final saturator completes the carbonatation. The target is the saturator feed flow, the flow of melt from the melter to the saturators, which the site uses as an indicator of production. This flow is coupled with the other variables through the material flow and the control loops of the line. Raw-sugar quality and the melt concentration govern how much melt the line can pass, because a high concentration impairs the flow, and the CO$_2$ supply and lime dosing of the saturators are adjusted to the incoming melt to hold the pH at its set point. The site developed Multistage Net to model this coupling across the stages. \Cref{tab:liquid-sugar-variables} lists the 25 recorded variables by stage. Raw-sugar quality and CaO concentration are analyzed once a day and held until the next analysis, whereas the process variables are logged every 15 minutes. The forecast horizon of 90 minutes matches the time material takes to pass through the line. According to the site's process description, raw sugar takes about 80 minutes through the mingler, heater, centrifuge, melter and saturators, plus a buffering mixer, so the horizon spans one passage of material through the line.

\begin{table}[t]
  \centering
  \footnotesize
  \renewcommand{\arraystretch}{1.0}
  \caption{Recorded variables of the liquid-sugar process.}
  \label{tab:liquid-sugar-variables}
  \begin{tabularx}{\linewidth}{@{}ll>{\raggedright\arraybackslash}Xll@{}}
    \toprule
    \hd{Stage} & \hd{Group} & \hd{Variables} & \hd{Source} & \hd{Interval} \\
    \midrule
    Feed & Raw-sugar quality & Pol, invert sugar, moisture, ash, filterability, color, alcohol floc & Analysis & Daily \\
    \addlinespace[2pt]
    1 & Melter & Melt concentration (Brix), melt temperature & Process log & 15 min \\
    \addlinespace[2pt]
    2 & CO$_2$ supply & Gas concentration, flow, pressure & Process log & 15 min \\
      & Saturators 1 and 2 & pH, temperature, lime flow of each, Saturator 1 feed ratio & Process log & 15 min \\
    \addlinespace[2pt]
    3 & Saturator 3 & pH, temperature & Process log & 15 min \\
    \addlinespace[2pt]
    2, 3 & Lime charge & CaO concentration of Saturators 1, 2 and 3 & Analysis & Daily \\
    \midrule
     & Target & Saturator feed flow & Process log & 15 min \\
    \bottomrule
  \end{tabularx}
\end{table}

\paragraph{Data.}
The evaluation uses the records from 30 April 2021 to 31 May 2022, containing 38,091 timestamps at the 15-minute interval. The records are used as logged by the plant. The site marks 40.57\% of the timestamps as anomalous, covering process stops and abnormal values. Each window uses the last 48 observations of all 25 variables, covering 12 hours, to forecast the next six observations of the target, covering 90 minutes. The lower part of \cref{fig:liquid-sugar-process} shows this input window and forecast horizon, where $y$ is the target and $x$ denotes the other 24 recorded variables. The windows that contain anomalous timestamps are removed, and the remaining windows are split chronologically into training, validation and test sets in an 8:1:1 ratio, giving 11,192, 1,399 and 1,399 windows. The test windows are the windows on which the site evaluated Multistage Net \citep{cho2024multistage}, so all models forecast the same target values.

\paragraph{Models.}
Multistage Net \citep{cho2024multistage}, the forecasting model in use at the site, serves as the reference. Multistage Net links stage-specific encoders through interstage blocks and takes the multivariate records of the line as input. The site supplied the forecasts of Multistage Net for the test windows. To give the foundation models the same kind of multivariate input, the general backbone and \mfm{} are adapted with AdaPTS \citep{benechehab2025adapts}, a lightweight adapter that maps the 25 variables into the input channels of the channel-independent backbone. Both models start from a forecasting head trained on the frozen backbone, as in the public forecasting tasks (\cref{sec:setup}), and the results of this linear probing alone are also reported. Hyperparameters are tuned on the validation set, and results are averaged over five random seeds. MAE is given in the flow unit of the site and MSE in the squared unit, and the unit is not disclosed for confidentiality.

\begin{table}[tb]
  \centering
  \small
  \caption{\sitetask{} feed-flow forecasting.}
  \label{tab:liquid-sugar}
  \setlength{\tabcolsep}{4.5pt}
  \begin{tabularx}{\linewidth}{@{}>{\raggedright\arraybackslash}X*{2}{w{c}{20pt}}@{\hspace{18pt}}c@{\hspace{18pt}}*{2}{w{c}{34pt}}@{}} 
    \toprule
    \multirow{2}{*}{\hd{Model}} & \multicolumn{2}{c@{\hspace{18pt}}}{\hd{Backbone}} & \multirow{2}{*}{\hd{Multivariate}} & \multicolumn{2}{@{}c@{}}{\hd{Forecast error} $\downarrow$} \\
    \cmidrule(l{4.5pt}r{18pt}){2-3}\cmidrule{5-6}
      & \hd{FM} & \hd{CPT} & & \hd{MSE} & \hd{MAE} \\
    \midrule
    Multistage Net \citep{cho2024multistage} {\footnotesize (existing primary process model)}
      & -- & -- & \checkmark & 48.88 & 4.54 \\
    \midrule
    General {\footnotesize (linear probing)} 
      & \checkmark & -- & -- & 50.60 & 4.77 \\
    \mfm{} {\footnotesize (linear probing)} 
      & \checkmark & \checkmark & -- & 48.61 & 4.66 \\
    \midrule
    General {\footnotesize (AdaPTS)}  
      & \checkmark & -- & \checkmark & 50.00 & 4.72 \\
    \hd{\mfm{}} {\footnotesize (AdaPTS)}  
      & \checkmark & \checkmark & \checkmark & \textbf{46.97} & \textbf{4.53} \\
    \bottomrule
   \end{tabularx}
  \par\vspace{4pt}
  \begin{minipage}{\linewidth}
    \footnotesize
    FM: foundation-model backbone; CPT: continual pretraining on manufacturing data. 
  \end{minipage}
\end{table}
\subsection{Overall results}
\label{sec:casestudy-overall}
\mfm{} adapted with AdaPTS outperformed Multistage Net, improving the test MSE from 48.88 to 46.97, a \textbf{3.9\% improvement} (\cref{tab:liquid-sugar}), and was better than the site model for all five random seeds. Compared with the general backbone adapted in the same way, \mfm{} was 6.1\% better, improving the MSE from 50.00 to 46.97. Adaptation to the multivariate records also improved on linear probing, which forecasts the target from its own history alone, for both backbones, from 48.61 to 46.97 for \mfm{} and from 50.60 to 50.00 for the general backbone. With linear probing alone, \mfm{} was already on par with the site model and better than the general backbone.

\subsection{Results by operating condition}
\label{sec:casestudy-conditions}

\begin{figure}[h]
  \centering
  {\small
  \captionsetup{position=top}
  \captionof{table}{Test MSE of the general backbone and \mfm{} relative to Multistage Net by flow change and load.}
  \label{tab:liquid-sugar-conditions}
  \setlength{\tabcolsep}{4pt}
  \newlength{\tabgapw}\newlength{\tabnumw}%
  \settowidth{\tabnumw}{$-$13.3\%}%
  \settowidth{\tabgapw}{\hd{MSE gap to Multistage Net} $\downarrow$}%
  \setlength{\tabgapw}{\dimexpr(\tabgapw-1em)/2\relax}%
  \newcommand{\gapcell}[1]{\makebox[\tabgapw]{#1}}%
  \newcommand{\gapval}[1]{\gapcell{\makebox[\tabnumw][r]{#1\%}}}%
  \begin{tabular*}{\linewidth}{@{\extracolsep{\fill}} l r r @{\hspace{2\tabcolsep}} c @{\extracolsep{0pt}\hspace{1em}} c @{\extracolsep{\fill}} >{\hspace{8pt}}l @{}}
    \toprule
    & & & \multicolumn{2}{@{}c@{}}{\hd{MSE gap to Multistage Net} $\downarrow$} & \\
    \cmidrule{4-5}
    \hd{Condition} & \hd{Samples} & \shortstack[r]{\hd{Share}\\\hd{of error}} & \gapcell{\hd{General}} & \gapcell{\hd{\mfm{}}} & \hd{Effect of \mfm{}} \\
    \midrule
    All test samples & 1,399 & 100\% & \gapval{$+$2.3} & \gapval{$-$3.9} & Overtakes the site model \\
    \midrule
    \multicolumn{6}{@{}l}{Flow change (next 90 min)} \\
    \quad Large change (top 10\%) & 140 & 56\% & \gapval{$-$4.3} & \gapval{$-$6.3} & Extends the lead \\
    \quad Small change (other 90\%) & 1,259 & 44\% & \gapval{$+$10.6} & \gapval{$-$0.9} & Closes most of the gap \\
    \midrule
    \multicolumn{6}{@{}l}{Load (current feed flow)} \\
    \quad High throughput & 467 & 19\% & \gapval{$-$10.1} & \gapval{$-$14.6} & Extends the lead \\
    \quad Medium throughput & 466 & 25\% & \gapval{$-$1.7} & \gapval{$-$4.8} & Extends the lead \\
    \quad Low throughput & 466 & 56\% & \gapval{$+$8.2} & \gapval{$+$0.0} & Closes most of the gap \\
    \bottomrule
  \end{tabular*}\par}
  \par\vspace{4pt}
  \begin{minipage}{\linewidth}
    \footnotesize
    Negative values indicate a lower MSE than Multistage Net.
  \end{minipage}

  \vspace{1.6em}
  \includegraphics[width=\linewidth]{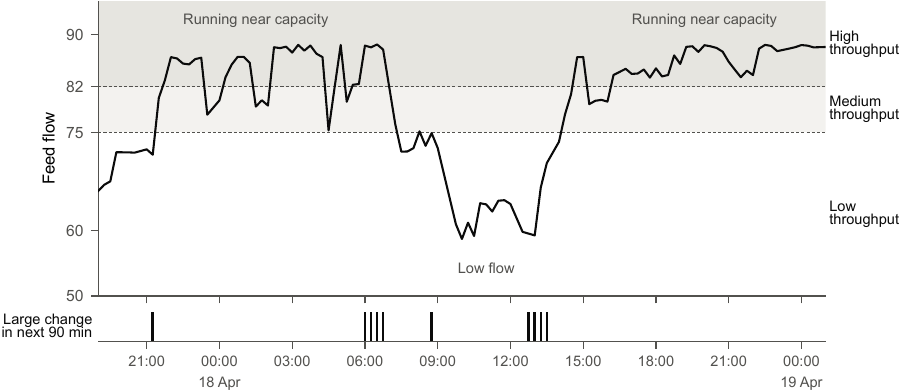}
  \caption{Feed flow over an example operating cycle of the test period.}
  \label{fig:liquid-sugar-cycle}
\end{figure}

To examine under which operating conditions each model is more accurate, the test samples are divided in two ways (\cref{tab:liquid-sugar-conditions}), and the general backbone and \mfm{} are compared after adaptation with AdaPTS, as in the rows marked (AdaPTS) in \cref{tab:liquid-sugar}. The first division is based on the change of the feed flow over the next 90 minutes. Because the feed flow sets the raw-material input of the downstream process, a large change of the flow requires the input to be adjusted in advance. The change of each sample is measured as the largest absolute difference between the actual flow at any of the six forecast steps and the current flow, the last observed value. The 10\% of samples with the largest change, a difference of at least 14.8, are taken as large changes and the rest as small changes. This division uses the actual future flow and therefore serves only for evaluation. The second division is based on the production load at the forecast time, which is known when the forecast is made. The line alternates between running near capacity and a low flow, so the samples are ranked by the current feed flow and divided into equal thirds of high, medium and low throughput, with boundaries at feed flows of 75 and 82. \Cref{fig:liquid-sugar-cycle} shows both divisions over one operating cycle of the test period, in which high throughput corresponds to running near capacity and low throughput mostly to the low flow, and the forecast times of large changes lie just before the flow moves between the two.

In \cref{tab:liquid-sugar-conditions}, the share of error is the part of the squared error of Multistage Net that falls in each group. The gap is the difference in MSE from Multistage Net, with negative values for a lower MSE, and the change of the gap from the general backbone to \mfm{} shows the effect of continual pretraining on manufacturing data. The general backbone already had a lower MSE than the site model on large changes and at high and medium load. On small changes and at low load, however, the MSE of the general backbone was 10.6 and 8.2\% higher than that of the site model. Continual pretraining closed these gaps. Relative to the general backbone, \mfm{} reduced the MSE by 10.4\% on small changes and 7.6\% at low load, so that \mfm{} was 0.9\% lower than the site model on small changes and on par with it at low load. Continual pretraining also widened the lead where the general backbone was already more accurate. On large changes, the MSE of \mfm{} was 6.3\% lower than that of the site model, against 4.3\% for the general backbone, and at high and medium load 14.6 and 4.8\% lower, against 10.1 and 1.7\%. Large changes are only a tenth of the samples but account for 56\% of the squared error, so the lead on these samples matters for the overall accuracy. \mfm{} had a lower MSE than the general backbone in every group for every random seed.

\FloatBarrier

\section{Conclusion}
\label{sec:conclusion}
We developed \mfm{} as a practical starting point for manufacturing time-series foundation modeling. Taking manufacturing as the organizing domain, we collected and standardized diverse manufacturing and related industrial records into a common pretraining corpus and learned a single shared backbone. The contribution lies in connecting this data integration to an implemented model that can be reused across downstream datasets and task types.

Forecasting and fault-classification experiments provide empirical support for this approach. Under identical downstream protocols, \mfm{} reduced MSE by 3.6\% on average across three public forecasting tasks and increased average macro-F1 from 74.1 to 77.8 across four classification tasks, a 5.0\% relative improvement over the general backbone. MSE decreased at every evaluated public forecasting horizon, and macro-F1 increased on the three classification tasks on which the general backbone was below the ceiling. In the \sitetask{} case study, \mfm{} also reduced MSE by 3.9\% relative to the process-specific Multistage Net. The documented corpus, shared backbone and evaluation together provide a basis for extending manufacturing foundation models to additional processes and applications. In future work, we will apply \mfm{} to a wider range of manufacturing sites.

\section*{Acknowledgments}
This research was supported in part by the Korea Planning \& Evaluation Institute of Industrial Technology (KEIT) funded by the Korea government (MOTIR) (RS-2025-25458052, Development of Core Technologies for Manufacturing Foundation Models / RS-2025-25450032, Development of AI-Driven Non-Destructive Inspection Equipment for Defect Detection and Analysis of High-Bandwidth Memory / RS-2026-25609983, Development of Core Technologies for an AI Foundation Model for Property Prediction of Materials (Compounds and Mixtures)); in part by the Korea Institute for Advancement of Technology (KIAT) grant funded by the Korea Government (MOTIR) (RS-2024-00409092, 2024 HRD Program for Industrial Innovation); in part by the Institute of Information \& Communications Technology Planning \& Evaluation (IITP)-Global Data-X Leader HRD program grant funded by the Korea government (MSIT) (IITP-2026-RS-2024-00441244); in part by the National Research Foundation of Korea (NRF) grant funded by the Korea government (MSIT) (RS-2025-16072964, Time series foundation model for Industrial data anomaly detection / RS-2026-25608412, Center for AI-Driven Next-Generation Operations Research (CANOR)).

\section*{Data Availability}
Public data sources and corpus construction are described in \cref{sec:corpus}. \sitetask{} and \chemtask{} data are proprietary and used under agreement.

\bibliographystyle{elsarticle-num-names}
\bibliography{references}

\Needspace{12\baselineskip}

\appendix
\crefalias{section}{appendix}
\crefalias{subsection}{appendix}
\crefalias{subsubsection}{appendix}
\counterwithin{figure}{section}
\counterwithin{table}{section}
\counterwithin{equation}{section}

\datarevisionstrue
\begingroup
\color{black}
\providecommand{\MFMretained}[1]{\textcolor{black}{#1}}
\setlength{\tabcolsep}{3.3pt}
\renewcommand{\arraystretch}{1.10}
\setlength{\LTpre}{6pt}
\setlength{\LTpost}{8pt}
\emergencystretch=2em

\section{Dataset Documentation and Preprocessing Details}
\label{app:corpus}\label{app:catalogue}

\subsection{Datasets used for pretraining}
\label{app:admitted}

Table~\ref{tab:admitted} reports the retained data and window counts for each dataset after preprocessing. A dataset is a separately identified collection, not an individual file, channel or window. Dataset IDs are assigned within this study and connect the dataset statistics and source tables. KAMP datasets are identified by process or equipment names; provider identifiers and source links identify the releases. File and segment counts refer only to files and segments that yield at least 1 retained window. The statistics describe the retained data rather than the full size of each original public release. A dataset may contain files with different sensor sets, and the same sensor column may satisfy the channel-selection criteria in 1 segment but not in another. The reported Min./Max. values are therefore the smallest and largest numbers of channels retained after cleaning among segments used to construct training or validation windows. For example, the retained data from the KAMP injection molding dataset consist of 1 file divided into 12 segments, with 26 or 27 retained channels per segment; variation does not require multiple files.

{\footnotesize
\begin{longtable}{@{}rP{3.85cm}rrrrrrl@{}}
\caption{Statistics for the 65 datasets used for pretraining, ordered by training-window count. ``Min.'' and ``Max.'' are the smallest and largest numbers of input channels retained after cleaning among a dataset's segments used to construct training or validation windows. Counts can differ because files contain different sensor sets or segment-specific filters remove different columns. The final column gives the ISIC Rev.\,4 manufacturing division associated with each dataset. $^{*}$~marks related-field datasets assigned to a manufacturing division by analogy. These datasets account for 18.72\% of training windows. Segments are records separated by the boundaries defined in Section~\ref{sec:standardization}, before splitting channels at long missing intervals.}\label{tab:admitted}\label{app:admitted-tab}\\
\toprule
ID & Dataset & Files & Segments & Min. & Max. & Train & Val. & ISIC \\
\midrule
\endfirsthead
\multicolumn{9}{@{}l}{\small\tablename\ \thetable\ (continued)} \\
\toprule
ID & Dataset & Files & Segments & Min. & Max. & Train & Val. & ISIC \\
\midrule
\endhead
\midrule
\multicolumn{9}{r@{}}{\footnotesize Continued on next page} \\
\endfoot
\bottomrule
\endlastfoot
1 & N-CMAPSS & 27 & 13,605 & 4 & 14 & 2,548,627 & 145,120 & C30 \\
2 & IMS Bearings (NASA) & 3 & 3 & 4 & 8 & 1,822,024 & 37,176 & C28 \\
3 & GREEND & 2,636 & 2,636 & 1 & 9 & 1,167,762 & 42,248 & C27$^{*}$ \\
4 & XJTU-SY Bearing & 9,216 & 9,216 & 2 & 2 & 1,161,216 & 18,432 & C28 \\
5 & Bosch CNC Machining & 44 & 1,702 & 3 & 3 & 1,027,986 & 18,207 & C28 \\
6 & NASA HIRF Battery & 53 & 53 & 17 & 17 & 863,192 & 17,153 & C30 \\
7 & 3W & 2,228 & 2,228 & 1 & 11 & 834,388 & 17,576 & C19$^{*}$ \\
8 & Oscillation Detection (ODADS) & 2 & 110,236 & 1 & 1 & 459,641 & 93,968 & C28 \\
9 & Gearbox Fault Detection (PHM 2009) & 560 & 560 & 3 & 3 & 428,280 & 8,394 & C28 \\
10 & Gas sensors: dynamic mixtures & 2 & 2 & 16 & 16 & 256,848 & 5,232 & C26 \\
11 & PHM 2018 Ion Mill Etching & 20 & 19,266 & 2 & 13 & 242,963 & 92,009 & C26 \\
12 & IndPenSim & 1 & 100 & 2,220 & 2,220 & 222,000 & 199,704 & C21 \\
13 & Gas sensors: temperature modulation & 13 & 13 & 18 & 18 & 132,039 & 2,570 & C26 \\
14 & KAMP: Heat-treatment predictive maintenance & 1 & 1 & 24 & 24 & 130,532 & 2,645 & C25 \\
15 & KAMP: Battery-pack quality assurance & 109 & 109 & 18 & 227 & 122,006 & 20,159 & C27 \\
16 & ManyWells & 3 & 6,000 & 17 & 21 & 115,885 & 0 & C19$^{*}$ \\
17 & Panasonic 18650PF Li-ion Battery & 76 & 76 & 2 & 7 & 87,952 & 1,628 & C27 \\
18 & Plastic Extrusion Defects & 1 & 1 & 264 & 264 & 85,345 & 1,580 & C22 \\
19 & Electricity Load Diagrams 2011--2014 & 1 & 1 & 370 & 370 & 79,848 & 1,516 & C27$^{*}$ \\
20 & NASA Battery (aging) & 34 & 3,001 & 3 & 6 & 44,204 & 13,426 & C27 \\
21 & KAMP: Injection molding & 1 & 12 & 26 & 27 & 34,453 & 659 & C22 \\
22 & Quality Prediction in a Mining Process & 1 & 1 & 23 & 23 & 31,354 & 623 & C20$^{*}$ \\
23 & GIMSCOP SISO control loops & 92 & 92 & 1 & 4 & 25,544 & 542 & C28 \\
24 & Household Electric Power & 1 & 1 & 7 & 7 & 25,217 & 475 & C27$^{*}$ \\
25 & Pump sensor data & 1 & 1 & 50 & 50 & 20,842 & 398 & C28 \\
26 & Robot Arm Position Accuracy Degradation & 18 & 18 & 70 & 72 & 19,111 & 1,279 & C28 \\
27 & NASA Milling & 1 & 996 & 1 & 1 & 15,658 & 996 & C28 \\
28 & One Year Industrial Component Degradation & 519 & 519 & 7 & 8 & 10,998 & 3,666 & C10 \\
29 & KAMP: Machine-part quality assurance & 1 & 1 & 10 & 10 & 10,265 & 319 & C25 \\
30 & Production Plant Data for Condition Monitoring & 10 & 10 & 23 & 25 & 9,980 & 248 & C28 \\
31 & KAMP: Melting tank & 1 & 1 & 3 & 3 & 4,797 & 96 & C10 \\
32 & NASA IGBT Accelerated Aging & 6 & 6 & 1 & 1 & 3,468 & 66 & C26 \\
33 & SACAC industrial PID data & 55 & 55 & 1 & 72 & 2,247 & 204 & C28 \\
34 & Multi-stage continuous-flow process & 1 & 1 & 81 & 81 & 1,873 & 81 & C28 \\
35 & KAMP: Battery-pack predictive maintenance & 4 & 4 & 4 & 5 & 1,320 & 37 & C27 \\
36 & CNC Mill Tool Wear & 17 & 17 & 40 & 41 & 1,188 & 471 & C28 \\
37 & NASA Fatigue Crack Growth in Aluminum Lap Joint & 95 & 95 & 1 & 2 & 1,166 & 189 & C25 \\
38 & KAMP: Cosmetics quality assurance & 1 & 1 & 11 & 11 & 1,054 & 20 & C20 \\
39 & Intelligent Manufacturing Dataset & 1 & 50 & 8 & 8 & 888 & 400 & C26 \\
40 & NASA Algae Raceway & 1 & 1 & 1 & 1 & 888 & 18 & C10$^{*}$ \\
41 & Solar Power Generation & 4 & 46 & 3 & 4 & 878 & 182 & C27$^{*}$ \\
42 & SECOM & 1 & 1 & 436 & 436 & 872 & 436 & C26 \\
43 & KAMP: Pasteurizer & 1 & 1 & 2 & 2 & 806 & 16 & C10 \\
44 & Renewable power plants & 1 & 1 & 38 & 38 & 777 & 37 & C27$^{*}$ \\
45 & Smart Manufacturing IoT-Cloud Monitoring & 1 & 50 & 6 & 7 & 692 & 311 & C28 \\
46 & Genesis Pick-and-Place Demonstrator & 5 & 5 & 5 & 8 & 608 & 34 & C28 \\
47 & KAMP: Forming quality assurance & 1 & 1 & 17 & 17 & 517 & 17 & C25 \\
48 & Beijing PM2.5 & 1 & 1 & 7 & 7 & 485 & 17 & C26$^{*}$ \\
49 & Steel Industry Energy Consumption & 1 & 1 & 7 & 7 & 469 & 7 & C24 \\
50 & Wind Turbine SCADA & 1 & 1 & 4 & 4 & 388 & 4 & C27$^{*}$ \\
51 & Versatile Production System & 3 & 3 & 1 & 13 & 281 & 17 & C28 \\
52 & KAMP: Surface-treatment resource optimization & 1 & 1 & 6 & 6 & 276 & 6 & C25 \\
53 & KAMP: Forming resource optimization & 6 & 6 & 1 & 1 & 262 & 6 & C25 \\
54 & Air Quality & 1 & 1 & 13 & 13 & 206 & 13 & C26$^{*}$ \\
55 & Business and Industry Reports & 1 & 168 & 1 & 1 & 168 & 2 & C28$^{*}$ \\
56 & KAMP: Resource optimization & 1 & 1 & 12 & 12 & 132 & 12 & C28 \\
57 & KAMP: Plating bath & 33 & 33 & 4 & 4 & 132 & 132 & C25 \\
58 & KAMP: Electrolytic degreasing & 33 & 33 & 3 & 3 & 99 & 99 & C25 \\
59 & SML2010 & 2 & 2 & 18 & 18 & 88 & 36 & C27$^{*}$ \\
60 & C-MAPSS & 2 & 2 & 18 & 21 & 39 & 0 & C30 \\
61 & Real-Time IoT-Driven Production System & 1 & 4 & 9 & 9 & 36 & 0 & C28 \\
62 & Oil well & 1 & 1 & 8 & 8 & 32 & 8 & C19$^{*}$ \\
63 & IoT-Integrated Predictive Maintenance & 1 & 3 & 7 & 7 & 21 & 0 & C28 \\
64 & Brent Oil Prices & 1 & 1 & 1 & 1 & 16 & 1 & C19$^{*}$ \\
65 & Industrial IoT Fault Detection & 1 & 1 & 3 & 3 & 3 & 0 & C28 \\
 & \textbf{Total} & \textbf{15,962} & \textbf{171,059} &  &  & \textbf{12,063,332} & \textbf{750,923} &  \\
\end{longtable}
}
{\small All datasets are publicly accessible. IDs connect this table to the dataset source table. ISIC codes combine manufacturing section C with a 2-digit division; the division hierarchy is shown in Figure~\ref{fig:coverage}. The assignments describe the represented process, equipment or related application, rather than the economic activity of the data provider. Min./Max. are channel counts per segment that yields retained windows. ManyWells supplies all 115,885 padded training windows.\par}

Table~\ref{tab:division-windows} aggregates the datasets and training windows of Table~\ref{tab:admitted} by division.

{\small
\begin{longtable}{@{}lP{7.4cm}rrr@{}}
\caption{Datasets and training windows by ISIC Rev.\,4 manufacturing division.}\label{tab:division-windows}\\
\toprule
Code & Division & Datasets & Training windows & Share \\
\midrule
\endfirsthead
\toprule
Code & Division & Datasets & Training windows & Share \\
\midrule
\endhead
\bottomrule
\endlastfoot
C10 & Food products & 4 & 17,489 & 0.1\% \\
C19 & Coke and refined petroleum products & 4 & 950,321 & 7.9\% \\
C20 & Chemicals and chemical products & 2 & 32,408 & 0.3\% \\
C21 & Pharmaceutical products & 1 & 222,000 & 1.8\% \\
C22 & Rubber and plastics products & 2 & 119,798 & 1.0\% \\
C24 & Basic metals & 1 & 469 & $<$0.1\% \\
C25 & Fabricated metal products & 8 & 143,249 & 1.2\% \\
C26 & Computer, electronic and optical products & 8 & 637,769 & 5.3\% \\
C27 & Electrical equipment & 11 & 1,530,440 & 12.7\% \\
C28 & Machinery and equipment n.e.c. & 21 & 4,997,531 & 41.4\% \\
C30 & Other transport equipment & 3 & 3,411,858 & 28.3\% \\
\midrule
 & Total & 65 & 12,063,332 & 100.0\% \\
\end{longtable}
}

\FloatBarrier
\Needspace{8\baselineskip}
\subsection{Dataset sources}
\label{app:sources}

Every dataset used for pretraining has a source entry in Table~\ref{tab:sources}, using links and identifiers from the dataset providers and collection catalogs. KAMP titles are given as English descriptions; the provider identifiers and source links identify the corresponding releases.

{\footnotesize
\begin{longtable}{@{}rP{9.40cm}P{4.50cm}@{}}
\caption{Sources for the 65 datasets used for pretraining. IDs match Table~\ref{tab:admitted}. Links and DOI metadata are taken from dataset-provider pages and collection catalogs; associated-paper DOIs are distinguished from dataset DOIs.}\label{tab:sources}\\
\toprule
ID & Provider title / dataset identification & Source link / DOI \\
\midrule
\endfirsthead
\multicolumn{3}{@{}l}{\small\tablename\ \thetable\ (continued)} \\
\toprule
ID & Provider title / dataset identification & Source link / DOI \\
\midrule
\endhead
\midrule
\multicolumn{3}{r@{}}{\footnotesize Continued on next page} \\
\endfoot
\bottomrule
\endlastfoot
1 & Turbofan Engine Degradation Simulation-2 (NASA PCoE data set \#17); citation title Aircraft Engine Run-to-Failure Dataset under real flight conditions & \href{https://www.nasa.gov/intelligent-systems-division/discovery-and-systems-health/pcoe/pcoe-data-set-repository/}{Dataset page} \\
2 & Bearings (NASA PCoE data set \#4); citation title Bearing Data Set (IMS, University of Cincinnati) & \href{https://www.nasa.gov/intelligent-systems-division/discovery-and-systems-health/pcoe/pcoe-data-set-repository/}{Dataset page} \\
3 & GREEND - An energy dataset of households in Austria and Italy & \href{https://sourceforge.net/projects/greend/files/}{Dataset page} \\
4 & XJTU-SY Bearing Datasets & \href{https://biaowang.tech/xjtu-sy-bearing-datasets/}{Dataset page} \\
5 & CNC Machining Data (boschresearch/CNC\_Machining: data set for process monitoring on CNC machines) & \href{https://github.com/boschresearch/CNC_Machining}{Dataset page}\newline\href{https://doi.org/10.1016/j.procir.2022.04.022}{\nolinkurl{10.1016/j.procir.2022.04.022}}\newline{\scriptsize DOI: associated paper} \\
6 & High-Intensity Radiated Field (HIRF) Battery (NASA PCoE data set \#15); citation title HIRF Battery Data Set & \href{https://www.nasa.gov/intelligent-systems-division/discovery-and-systems-health/pcoe/pcoe-data-set-repository/}{Dataset page} \\
7 & 3W Dataset (Petrobras 3W Project) & \href{https://github.com/petrobras/3W}{Dataset page}\newline\href{https://doi.org/10.1038/s41597-026-07225-z}{\nolinkurl{10.1038/s41597-026-07225-z}}\newline\href{https://doi.org/10.1016/j.petrol.2019.106223}{\nolinkurl{10.1016/j.petrol.2019.106223}}\newline{\scriptsize DOI: associated paper} \\
8 & Oscillation detection artificial dataset (ODADS) & \href{https://www.ufrgs.br/gimscop/repository/sisoviewer/datasets/}{Dataset page} \\
9 & Gearbox Fault Detection Dataset, PHM Data Challenge 2009 & \href{https://c3.ndc.nasa.gov/dashlink/resources/997/}{Dataset page} \\
10 & Gas sensor array under dynamic gas mixtures & \href{https://archive.ics.uci.edu/dataset/322/gas+sensor+array+under+dynamic+gas+mixtures}{Dataset page}\newline\href{https://doi.org/10.24432/C5WP4C}{\nolinkurl{10.24432/C5WP4C}} \\
11 & PHM Data Challenge 2018 (ion mill etching tool fault prediction; PHM Society 2018 Conference) & \href{https://phmsociety.org/conference/annual-conference-of-the-phm-society/annual-conference-of-the-prognostics-and-health-management-society-2018-b/phm-data-challenge-6/}{Dataset page} \\
12 & Data for: Modern day monitoring and control challenges outlined on an industrial-scale benchmark fermentation process & \href{https://data.mendeley.com/datasets/pdnjz7zz5x/2}{Dataset page}\newline\href{https://doi.org/10.17632/pdnjz7zz5x.2}{\nolinkurl{10.17632/pdnjz7zz5x.2}} \\
13 & Gas sensor array temperature modulation & \href{https://archive.ics.uci.edu/dataset/487/gas+sensor+array+temperature+modulation}{Dataset page}\newline\href{https://doi.org/10.24432/C5S302}{\nolinkurl{10.24432/C5S302}} \\
14 & KAMP: Heat-treatment predictive maintenance & \href{https://www.kamp-ai.kr/aidataDetail?DATASET_SEQ=43}{KAMP dataset 43} \\
15 & KAMP: Battery-pack quality assurance & \href{https://www.kamp-ai.kr/aidataDetail?DATASET_SEQ=58}{KAMP dataset 58} \\
16 & ManyWells: simulation of multiphase flow in thousands of wells (ManyWells datasets) & \href{https://huggingface.co/datasets/solution-seeker-as/manywells}{Dataset page}\newline\href{https://doi.org/10.1016/j.geoen.2025.214226}{\nolinkurl{10.1016/j.geoen.2025.214226}}\newline{\scriptsize DOI: associated paper} \\
17 & Panasonic 18650PF Li-ion Battery Data & \href{https://data.mendeley.com/datasets/wykht8y7tg/1}{Dataset page}\newline\href{https://doi.org/10.17632/wykht8y7tg.1}{\nolinkurl{10.17632/wykht8y7tg.1}} \\
18 & Find a defect in the production (Kaggle; Description of the extrusion process and the main problems) & \href{https://www.kaggle.com/datasets/podsyp/find-a-defect-in-the-production-extrusion-line}{Dataset page} \\
19 & ElectricityLoadDiagrams20112014 & \href{https://archive.ics.uci.edu/dataset/321/electricityloaddiagrams20112014}{Dataset page}\newline\href{https://doi.org/10.24432/C58C86}{\nolinkurl{10.24432/C58C86}} \\
20 & Batteries (NASA PCoE data set \#5); citation title Battery Data Set & \href{https://www.nasa.gov/intelligent-systems-division/discovery-and-systems-health/pcoe/pcoe-data-set-repository/}{Dataset page} \\
21 & KAMP: Injection molding & \href{https://www.kamp-ai.kr/aidataDetail?DATASET_SEQ=4}{KAMP dataset 4} \\
22 & Quality Prediction in a Mining Process & \href{https://www.kaggle.com/datasets/edumagalhaes/quality-prediction-in-a-mining-process}{Dataset page} \\
23 & Industrial datasets SISO-RAW / SISO-SEL / SISO-SAMP (GIMSCOP/UFRGS SISO Viewer datasets) & \href{https://www.ufrgs.br/gimscop/repository/sisoviewer/datasets/}{Dataset page}\newline\href{https://doi.org/10.1016/j.compchemeng.2020.107198}{\nolinkurl{10.1016/j.compchemeng.2020.107198}}\newline{\scriptsize DOI: associated paper} \\
24 & Individual Household Electric Power Consumption & \href{https://archive.ics.uci.edu/dataset/235/individual+household+electric+power+consumption}{Dataset page}\newline\href{https://doi.org/10.24432/C58K54}{\nolinkurl{10.24432/C58K54}} \\
25 & pump\_sensor\_data (Pump sensor data for predictive maintenance) & \href{https://www.kaggle.com/datasets/nphantawee/pump-sensor-data}{Dataset page} \\
26 & Degradation Measurement of Robot Arm Position Accuracy & \href{https://doi.org/10.18434/M31962}{Dataset page}\newline\href{https://doi.org/10.18434/M31962}{\nolinkurl{10.18434/M31962}} \\
27 & Milling (NASA PCoE data set \#3); citation title Milling Data Set & \href{https://www.nasa.gov/intelligent-systems-division/discovery-and-systems-health/pcoe/pcoe-data-set-repository/}{Dataset page} \\
28 & One Year Industrial Component Degradation & \href{https://www.kaggle.com/datasets/inIT-OWL/one-year-industrial-component-degradation}{Dataset page} \\
29 & KAMP: Machine-part quality assurance & \href{https://www.kamp-ai.kr/aidataDetail?DATASET_SEQ=59}{KAMP dataset 59} \\
30 & Production Plant Data for Condition Monitoring & \href{https://www.kaggle.com/datasets/inIT-OWL/production-plant-data-for-condition-monitoring}{Dataset page} \\
31 & KAMP: Melting tank & \href{https://www.kamp-ai.kr/aidataDetail?DATASET_SEQ=8}{KAMP dataset 8} \\
32 & Insulated-Gate Bipolar Transistor (IGBT) Accelerated Aging (NASA PCoE data set \#8); citation title IGBT Accelerated Aging Data Set & \href{https://www.nasa.gov/intelligent-systems-division/discovery-and-systems-health/pcoe/pcoe-data-set-repository/}{Dataset page} \\
33 & SACAC Data Repositories (industrial PID control-loop data repository, South African Council for Automation and Control) & \href{https://sacac.org.za/resources/}{Dataset page}\newline\href{https://doi.org/10.1016/j.ifacol.2018.06.173}{\nolinkurl{10.1016/j.ifacol.2018.06.173}}\newline{\scriptsize DOI: associated paper} \\
34 & Multi-stage continuous-flow manufacturing process & \href{https://www.kaggle.com/datasets/supergus/multistage-continuousflow-manufacturing-process}{Dataset page} \\
35 & KAMP: Battery-pack predictive maintenance & \href{https://www.kamp-ai.kr/aidataDetail?DATASET_SEQ=57}{KAMP dataset 57} \\
36 & CNC Mill Tool Wear & \href{https://www.kaggle.com/datasets/shasun/tool-wear-detection-in-cnc-mill}{Dataset page} \\
37 & Fatigue Crack Growth in Aluminum Lap Joint (NASA PCoE data set \#18; PHM 2019 Data Challenge data) & \href{https://www.nasa.gov/intelligent-systems-division/discovery-and-systems-health/pcoe/pcoe-data-set-repository/}{Dataset page} \\
38 & KAMP: Cosmetics quality assurance & \href{https://www.kamp-ai.kr/aidataDetail?DATASET_SEQ=42}{KAMP dataset 42} \\
39 & Intelligent Manufacturing Dataset & \href{https://www.kaggle.com/datasets/ziya07/intelligent-manufacturing-dataset}{Dataset page} \\
40 & Algae Raceway (NASA PCoE data set \#1); citation title Algae Raceway Data Set & \href{https://www.nasa.gov/intelligent-systems-division/discovery-and-systems-health/pcoe/pcoe-data-set-repository/}{Dataset page} \\
41 & Solar Power Generation Data & \href{https://www.kaggle.com/datasets/anikannal/solar-power-generation-data}{Dataset page} \\
42 & SECOM & \href{https://archive.ics.uci.edu/dataset/179/secom}{Dataset page}\newline\href{https://doi.org/10.24432/C54305}{\nolinkurl{10.24432/C54305}} \\
43 & KAMP: Pasteurizer & \href{https://www.kamp-ai.kr/aidataDetail?DATASET_SEQ=10}{KAMP dataset 10} \\
44 & Data Package Renewable power plants (Open Power System Data) & \href{https://data.open-power-system-data.org/renewable_power_plants/2020-08-25}{Dataset page}\newline\href{https://doi.org/10.25832/renewable_power_plants/2020-08-25}{\nolinkurl{10.25832/renewable_power_plants/2020-08-25}} \\
45 & Smart Manufacturing IoT-Cloud Monitoring Dataset & \href{https://www.kaggle.com/datasets/ziya07/smart-manufacturing-iot-cloud-monitoring-dataset}{Dataset page} \\
46 & Genesis demonstrator data for machine learning & \href{https://www.kaggle.com/datasets/inIT-OWL/genesis-demonstrator-data-for-machine-learning}{Dataset page} \\
47 & KAMP: Forming quality assurance & \href{https://www.kamp-ai.kr/aidataDetail?DATASET_SEQ=49}{KAMP dataset 49} \\
48 & Beijing PM2.5 & \href{https://archive.ics.uci.edu/dataset/381/beijing+pm2+5+data}{Dataset page}\newline\href{https://doi.org/10.24432/C5JS49}{\nolinkurl{10.24432/C5JS49}} \\
49 & Steel Industry datasets (Kaggle; Analyzing Energy Consumption and Environmental Impact in the Steel Industry) & \href{https://www.kaggle.com/datasets/ayushparwal2026/steel-industry-datasets}{Dataset page} \\
50 & Wind Turbine Scada Dataset (2018 Scada Data of a Wind Turbine in Turkey) & \href{https://www.kaggle.com/datasets/berkerisen/wind-turbine-scada-dataset}{Dataset page} \\
51 & Versatile Production System & \href{https://www.kaggle.com/datasets/inIT-OWL/versatileproductionsystem}{Dataset page} \\
52 & KAMP: Surface-treatment resource optimization & \href{https://www.kamp-ai.kr/aidataDetail?DATASET_SEQ=41}{KAMP dataset 41} \\
53 & KAMP: Forming resource optimization & \href{https://www.kamp-ai.kr/aidataDetail?DATASET_SEQ=46}{KAMP dataset 46} \\
54 & Air Quality & \href{https://archive.ics.uci.edu/dataset/360/air+quality}{Dataset page}\newline\href{https://doi.org/10.24432/C59K5F}{\nolinkurl{10.24432/C59K5F}} \\
55 & Business and Industry Reports (7,000 economics time series for 1956--2017) & \href{https://www.kaggle.com/datasets/census/business-and-industry-reports}{Dataset page} \\
56 & KAMP: Resource optimization & \href{https://www.kamp-ai.kr/aidataDetail?DATASET_SEQ=27}{KAMP dataset 27} \\
57 & KAMP: Plating bath & \href{https://www.kamp-ai.kr/aidataDetail?DATASET_SEQ=21}{KAMP dataset 21} \\
58 & KAMP: Electrolytic degreasing & \href{https://www.kamp-ai.kr/aidataDetail?DATASET_SEQ=20}{KAMP dataset 20} \\
59 & SML2010 & \href{https://archive.ics.uci.edu/dataset/274/sml2010}{Dataset page}\newline\href{https://doi.org/10.24432/C5RS3S}{\nolinkurl{10.24432/C5RS3S}} \\
60 & CMAPSS Jet Engine Simulated Data & \href{https://data.nasa.gov/dataset/cmapss-jet-engine-simulated-data}{Dataset page} \\
61 & Real-Time IoT-Driven Production System Dataset & \href{https://www.kaggle.com/datasets/programmer3/real-time-iot-driven-production-system-dataset}{Dataset page} \\
62 & Oil well (Oil well operation parameters (2013--2021)) & \href{https://www.kaggle.com/datasets/ruslanzalevskikh/oil-well}{Dataset page} \\
63 & IoT-Integrated Predictive Maintenance Dataset & \href{https://www.kaggle.com/datasets/ziya07/iot-integrated-predictive-maintenance-dataset}{Dataset page} \\
64 & Brent Oil Prices (Kaggle; from U.S. EIA Europe Brent Spot Price FOB (Dollars per Barrel)) & \href{https://www.kaggle.com/datasets/mabusalah/brent-oil-prices}{Dataset page} \\
65 & Industrial IoT Fault Detection Dataset & \href{https://www.kaggle.com/datasets/ziya07/industrial-iot-fault-detection-dataset}{Dataset page} \\
\end{longtable}
}
{\small KAMP titles are English descriptions; the source links and provider identifiers identify the corresponding releases. Links identify the source collections; the DOI notes distinguish dataset releases from associated publications.\par}

\FloatBarrier
\Needspace{16\baselineskip}
\subsection{Held-out datasets}
\label{app:heldout}

Table~\ref{tab:heldout} lists the 6 forecasting and fault-classification datasets held out from manufacturing pretraining. The complete downstream evaluation suite also includes site datasets outside the collected pretraining candidates.

{\small
\begin{longtable}{@{}P{10.1cm}P{4cm}@{}}
\caption{Six forecasting and fault-classification datasets held out from manufacturing pretraining.}\label{tab:heldout}\\
\toprule
Held-out dataset & Evaluation task \\
\midrule
\endfirsthead
\multicolumn{2}{@{}l}{\small\tablename\ \thetable\ (continued)} \\
\toprule
Held-out dataset & Evaluation task \\
\midrule
\endhead
\midrule
\multicolumn{2}{r@{}}{\footnotesize Continued on next page} \\
\endfoot
\bottomrule
\endlastfoot
Appliances Energy Prediction & Forecasting \\
Power Consumption of Tetouan City & Forecasting \\
Coal-Fired Boiler Zhejiang & Forecasting \\
Tennessee Eastman & Fault classification \\
Turning Dataset for Chatter Diagnosis & Fault classification \\
Condition monitoring of hydraulic systems & Fault classification \\
\end{longtable}
}

\subsection{Excluded datasets}
\label{app:excluded}

We assign each exclusion decision its recorded primary reason: D1, non-temporal records (14); D2, unresolved recording structure (3); D3, no usable input channels (2); or D4, insufficient length (15). These reasons correspond to the exclusion criteria in Table~\ref{tab:admission}. D2 and D3 are assessed using the retrieved data files. The public collections documented in this appendix comprise 65 datasets used for pretraining, 6 held out for forecasting or fault classification, and 34 excluded datasets. KAMP is included within this public collection: 14 of the 16 examined KAMP datasets are used for pretraining, while 2 yield no windows after segmentation. Table~\ref{tab:excluded} lists all 34 excluded datasets. The common file-selection rules are given in Appendix~\ref{app:hyper}.

{\footnotesize
\begin{longtable}{@{}P{4.1cm}P{2.6cm}P{7.1cm}@{}}
\caption{Excluded datasets, grouped by exclusion reason. Excluded datasets include candidates skipped before loading and candidates yielding no windows after valid preprocessing.}\label{tab:excluded}\label{app:excluded-tab}\\
\toprule
Dataset & Reason & Explanation \\
\midrule
\endfirsthead
\multicolumn{3}{@{}l}{\small\tablename\ \thetable\ (continued)} \\
\toprule
Dataset & Reason & Explanation \\
\midrule
\endhead
\midrule
\multicolumn{3}{r@{}}{\footnotesize Continued on next page} \\
\endfoot
\bottomrule
\endlastfoot
3D Printer & D4: Insufficient length & All recovered segments are shorter than 512 steps; maximum length 50. \\
Chemical Production India 2013 to 2020 & D4: Insufficient length & All recovered segments are shorter than 512 steps; maximum length 92. \\
Green House Gas Produce by Different Industry & D4: Insufficient length & Only 13 yearly observations after recovering the time axis. \\
KAMP: Hot-air drying equipment & D4: Insufficient length & Process-level segmentation yields 36-step runs, below the 512-step requirement. \\
KAMP: Process operation optimization & D4: Insufficient length & Lot-level segmentation yields 69-step batches, below the 512-step requirement. \\
Manufacturing Defects & D4: Insufficient length & All recovered segments are shorter than 512 steps; maximum length 320. \\
NASA\_12\_Capacitor Electrical Stress & D4: Insufficient length & Insufficient usable sequence length after interpreting the column-wise time axis. \\
NASA\_14\_Capacitor Electrical Stress-2 & D4: Insufficient length & All recovered segments are shorter than 512 steps; maximum length 11. \\
NASA\_9\_Trebuchet & D4: Insufficient length & All recovered segments are shorter than 512 steps; maximum length 55. \\
OECD Data - Crude Oil Production & D4: Insufficient length & All recovered segments are shorter than 512 steps; maximum length 58. \\
Oil and Gas & D4: Insufficient length & All recovered segments are shorter than 512 steps; maximum length 83. \\
PHM 2008 Challenge & D4: Insufficient length & All recovered segments are shorter than 512 steps; maximum length 364. \\
Productivity Prediction of Garment Employees & D4: Insufficient length & All recovered segments are shorter than 512 steps; maximum length 59. \\
Robot Execution Failures & D4: Insufficient length & All recovered segments are shorter than 512 steps; maximum length 15. \\
U.S. Crude Oil Imports & D4: Insufficient length & All recovered segments are shorter than 512 steps; maximum length 362. \\
AssetOpsBench & D3: No usable input channels & No usable input channel remains in the retrieved files after filtering. \\
ECO dataset & D3: No usable input channels & Retrieved files contain occupancy labels only; no input time series remains after filtering. \\
AI4I 2020 Predictive Maintenance Dataset & D1: Non-temporal records & Independent machine snapshots. \\
APS Failure at Scania Trucks & D1: Non-temporal records & Independent truck-level records. \\
Athabasca Oil Sands Dataset (McMurray Formation) & D1: Non-temporal records & Spatial depth, rather than time, indexes the records. \\
Bosch Production Line Performance & D1: Non-temporal records & Independent part-level measurements. \\
Combined Cycle Power Plant & D1: Non-temporal records & Independent operating points. \\
Condition Based Maintenance of Naval Propulsion Plants & D1: Non-temporal records & Independent steady-state operating points. \\
Wafer Manufacturing (feature table) & D1: Non-temporal records & Extracted feature vectors for individual wafers. \\
Diesel Engine Faults Features & D1: Non-temporal records & Extracted frequency-domain features. \\
Electrical Grid Stability Simulated Data & D1: Non-temporal records & Independent stability scenarios. \\
Gas Sensor Array Drift at Different Concentrations & D1: Non-temporal records & Extracted feature table; distinct from the 2 retained gas-sensor time-series datasets. \\
Industrial IoT Dataset (Synthetic) & D1: Non-temporal records & Rows describe different machines rather than successive observations of 1 machine. \\
Maintenance Action Recommendation & D1: Non-temporal records & Categorical event records rather than continuous time-series measurements. \\
Manufacturing cost & D1: Non-temporal records & Cost--quantity relationship without a temporal observation axis. \\
Superconductivity & D1: Non-temporal records & Materials feature table with critical-temperature targets. \\
Battery cycle-life prediction & D2: Unresolved recording structure & Incomplete extraction without cell, cycle or variable identity; the observation order and channel identities cannot be established. \\
CFRP Automatic Fiber Placement & D2: Unresolved recording structure & Pre-windowed export without verified experiment boundaries. \\
Siemens Four-Tank Batch & D2: Unresolved recording structure & Pre-windowed export without verified batch boundaries or channel identity. \\
\end{longtable}
}
{\small All 34 entries are public datasets; 2 were obtained through KAMP. The appendix documents 65 datasets used for pretraining, 6 forecasting or fault-classification holdouts, and 34 excluded datasets.\par}

\FloatBarrier
\Needspace{8\baselineskip}
\subsection{Preprocessing settings} 
\label{app:hyper}

The same loader applies the rules in Table~\ref{tab:hyper} to all datasets. The table follows the execution order, with the near-constant and low-cardinality filters applied after missing-value handling and before window construction. File selection and input-variable exclusions are dataset-specific. Identifier and time columns are retained until segmentation and then removed from the model inputs. A segment is a record separated by the recording boundaries defined in Section~\ref{sec:standardization}. Each channel is processed separately on either side of a long missing interval.

{\small
\begin{longtable}{@{}P{3.8cm}P{10.9cm}@{}}
\caption{Detailed preprocessing and sample-construction settings.}\label{tab:hyper}\\
\toprule
Operation & Setting or rule \\
\midrule
\endfirsthead
\multicolumn{2}{@{}l}{\small\tablename\ \thetable\ (continued)}\\
\toprule Operation & Setting or rule \\ \midrule
\endhead
\midrule\multicolumn{2}{r@{}}{\footnotesize Continued on next page}\\\endfoot
\bottomrule\endlastfoot
File selection & Read designated time-series data files; exclude metadata, labels, summaries, derived copies and duplicate exports. \\
Temporal segmentation & Separate physical units or production/test runs using identifiers, timestamp resets or a separate identifier file with 1 entry per data row. Preserve the order of observations within each resulting segment. Timestamp gaps alone do not cause a split. \\
Text-to-number conversion & Remove enclosing brackets and surrounding whitespace, then convert numbers stored as text into numeric values. At least 50\% of the entries in a text column must convert successfully before further cleaning. \\
Excluded input columns & Remove configured time/calendar fields, row indices, entity or lot identifiers, labels and inspection results, status/alarm/error codes and counters that report running totals. Also exclude unnamed, blank-name and index columns. \\
Missing-data threshold & Within each segment, discard columns containing only missing values and columns with at least 30\% missing entries. \\
Short missing intervals & Apply linear interpolation to intervals of 1--31 consecutive missing entries. At the beginning or end of a segment, fill the interval with the nearest observed value. \\
Long missing intervals & Remove intervals of at least 32 consecutive missing entries, including those at the beginning or end of a segment. Process the remaining portions of each channel separately. \\
Column filters & Remove columns with standard deviation below $10^{-6}$, and columns with at most 2 distinct observed values before interpolation within the segment. \\
Minimum input requirements & At least 1 usable channel and normally at least 512 observations per segment or uninterrupted portion of a channel. \\
Short-series exception & ManyWells only: the configured padding path accepts segments of 256--511 steps; the retained well records have 500 steps and receive 12 leading zeros. All padded windows enter training. \\
Window length and stride & 512 steps and 512 steps, independently for each uninterrupted portion of a retained channel; discard a shorter remainder. \\
Window-level quality control & Replace NaN/$\pm\infty$ by 0; then discard windows whose float32 standard deviation is non-finite or below $10^{-6}$. Use non-padding positions for the standard deviation of padded windows. \\
Validation allocation & For $n\geq2$ valid windows in an uninterrupted portion of a channel, reserve the last $\max(1,\lfloor0.02n\rfloor)$; for $n=1$, use the window for training. \\
Validity mask & Padding has validity 0. Non-padding values, including interpolated values, have validity 1. Normalization uses valid positions. \\
Reconstruction masking & Select only fully valid patches for reconstruction masking; loss is evaluated at the intersection of reconstruction-masked and valid positions. \\
Validation use & Monitoring reconstruction loss only; no early stopping or validation-based checkpoint selection. \\
Sampling and exposure & Uniform window shuffling without a per-dataset cap. 2 epochs with batch size 2,048 and incomplete-batch removal yield 5,890 steps per epoch, omit 612 window entries per epoch, and give $2\times5{,}890\times2{,}048=24{,}125{,}440$ sample exposures. \\
\end{longtable}}

The thresholds of 50\% successful text-to-number conversion, 30\% missingness, 32 consecutive missing entries, standard deviation $10^{-6}$ and at most 2 distinct observed values are implementation settings for this corpus. The cited literature motivates the processing principles.

For an uninterrupted portion of a channel yielding $n$ valid windows, the validation allocation is
\begin{equation}
n_{\mathrm{val}}=\begin{cases}
0, & n\leq1,\\
\max(1,\lfloor0.02n\rfloor), & n\geq2.
\end{cases}
\end{equation}
The final $n_{\mathrm{val}}$ windows enter validation and the preceding windows enter training. The minimum allocation of 1 validation window explains why the realized fraction is 5.86\%, rather than the nominal 2\%. We generally discard channel sequences shorter than 512 time steps. For ManyWells, we preserve each complete 500-step trajectory of simulated multiphase flow in an oil well by prepending 12 zeros, following the padding convention of the general backbone. This yields 115,885 training windows (0.96\% of training), each containing 97.7\% simulation data and 2.3\% padding. The validity mask marks padding as 0 and non-padding positions, including interpolated values, as 1; padded windows enter training only. Column filtering removes near-constant channels, whereas the window check also removes near-constant intervals within varying channels.

\par
\endgroup

\datarevisionsfalse
\section{Details of the Comparison of Manufacturing and General Time Series}
\label{app:analysis}

This appendix gives the details behind \cref{sec:analysis}. \Cref{app:samples} shows example windows of the two samples, \cref{app:characteristics} defines the ten characteristics, \cref{app:embedding} gives the computation of the embedding score, and \cref{app:downstream-chars} places the downstream datasets against the two samples. All analyses use the same samples of 46,902 general windows and 597,372 manufacturing windows.

\subsection{Example windows}
\label{app:samples}

\begin{figure}[htb]
  \centering
  \includegraphics[width=\linewidth]{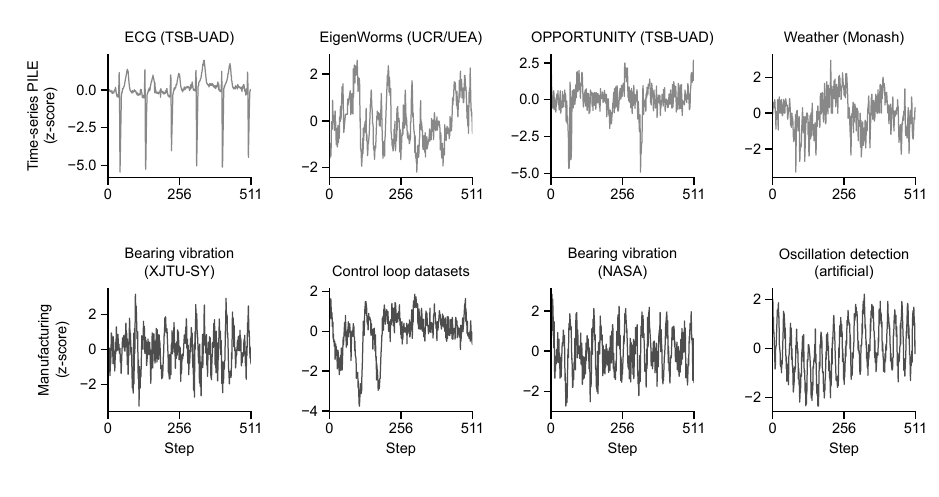}
  \caption{Example windows from the general (top) and manufacturing (bottom) samples. Each window has 512 observations and is standardized to zero mean and unit variance.}
  \label{fig:raw-windows}
\end{figure}

\Cref{fig:raw-windows} shows four windows from distinct sources for each sample, general in the top row and manufacturing in the bottom row. In each sample, the windows are those nearest the median vector of the ten characteristics in Mahalanobis distance, with one window per source.

\subsection{Formulas for the time-series characteristics}
\label{app:characteristics}
\label{app:distribution-comparison}
\label{app:w1-reference}

This section writes out the ten characteristics of \cref{sec:analysis} as formulas, following the four aspects used there. Each characteristic is computed on a standardized window $x_1,\dots,x_n$ with $n=512$ and mean $\bar{x}$. For numerical stability, the implementation adds $\varepsilon=10^{-8}$ to the denominators of the two strengths and of the power shares and to the arguments of the logarithms in the two entropies; the formulas below omit this constant.

\paragraph{Trend and seasonality.}
Trend strength and seasonal strength measure how much of the variation a slowly varying trend and a repeating seasonal pattern explain. STL~\citep{cleveland1990stl} splits the window into a trend $T_t$, a seasonal pattern $S_t$ and a remainder $R_t$, so that $x_t=T_t+S_t+R_t$. The seasonal period is set for each window from its dominant frequency: with $k^{\ast}$ the index of the largest spectral power $P_k$ defined below, the period is $n/k^{\ast}$ rounded to the nearest integer and limited to between 8 and 128 time steps. The other STL settings are the defaults of statsmodels~\citep{seabold2010statsmodels}. Trend strength compares the variance of the remainder with the variance of the trend and the remainder together, and seasonal strength does the same for the seasonal pattern,
\[
F_T=\max\!\left(0,\,1-\frac{\operatorname{Var}(R)}{\operatorname{Var}(T+R)}\right),\qquad
F_S=\max\!\left(0,\,1-\frac{\operatorname{Var}(R)}{\operatorname{Var}(S+R)}\right),
\]
where $\operatorname{Var}$ is the variance over the window. When the remainder is small relative to the component, the ratio is close to 0 and the strength approaches 1. Taking the maximum with 0 keeps both values between 0 and 1.

\paragraph{Persistence.}
Persistence is the tendency of the signal to stay near its recent values. The lag-1 autocorrelation is the correlation between consecutive values,
\[
\rho_1=\frac{\sum_{t=1}^{n-1}(x_t-\bar{x})(x_{t+1}-\bar{x})}{\sum_{t=1}^{n}(x_t-\bar{x})^2}.
\]

The increment scaling exponent describes how the typical change between two values grows with the lag $\tau$ between them. The typical change at lag $\tau$ is the mean absolute increment
\[
m(\tau)=\frac{1}{n-\tau}\sum_{t=1}^{n-\tau}\bigl\lvert x_{t+\tau}-x_t\bigr\rvert ,
\]
computed for the lags $\mathcal{T}=\{2,4,8,16,32,64\}$. The exponent is the least-squares slope of $\log m(\tau)$ against $\log\tau$ over these lags, limited to the range from 0 to 2,
\[
H=\min\biggl\{2,\,\max\biggl\{0,\,\frac{\sum_{\tau\in\mathcal{T}}(u_\tau-\bar{u})(v_\tau-\bar{v})}{\sum_{\tau\in\mathcal{T}}(u_\tau-\bar{u})^2}\biggr\}\biggr\},\qquad u_\tau=\log\tau,\quad v_\tau=\log m(\tau),
\]
where $\bar{u}$ and $\bar{v}$ are the averages of $u_\tau$ and $v_\tau$ over $\mathcal{T}$. Lags with $m(\tau)\leq\varepsilon$ are left out, and $H$ is undefined when fewer than three lags remain. If the typical change does not grow with the lag, as for independent noise, $m(\tau)$ stays flat and $H$ is near 0. The more changes accumulate over time, the faster $m(\tau)$ grows and the larger $H$ becomes.

\paragraph{Irregularity.}
Irregularity is how often and how unpredictably the signal changes. A point is a turning point when the direction of the signal changes at it, so that the increments on its two sides differ in sign. A zero increment counts as a direction of its own, so the start and the end of a flat stretch are also counted. The turning-point rate is the fraction of interior points with this property,
\[
\mathrm{TPR}=\frac{1}{n-2}\sum_{t=2}^{n-1}\mathbb{I}\bigl[\operatorname{sgn}(x_t-x_{t-1})\neq\operatorname{sgn}(x_{t+1}-x_t)\bigr],
\]
where $\operatorname{sgn}$ takes the values $-1$, 0 and 1, and $\mathbb{I}[\cdot]$ is 1 when its condition holds and 0 otherwise.

Permutation entropy~\citep{bandt2002permutation} looks at the rank order within each run of three consecutive values $(x_t,x_{t+1},x_{t+2})$, which matches one of the $3!=6$ possible orderings. With $p(\pi)$ the relative frequency of ordering $\pi$ over $t=1,\dots,n-2$,
\[
\mathrm{PE}=-\frac{1}{\log 6}\sum_{\pi}p(\pi)\log p(\pi),
\]
where the sum runs over the orderings that occur. Dividing by $\log 6$, the entropy obtained when all orderings are equally frequent, makes PE equal to 1 in that case. PE is therefore high when the local ups and downs are hard to anticipate.

Spectral entropy applies the same idea to frequencies. The power of the window at frequency $k/n$ is
\[
P_k=\Bigl\lvert\sum_{t=1}^{n}(x_t-\bar{x})\,e^{-2\pi\mathrm{i}kt/n}\Bigr\rvert^2,\qquad k=1,\dots,K,\quad K=\lfloor n/2\rfloor,
\]
and $q_k=P_k/\sum_{j=1}^{K}P_j$ is its share of the total power. Then
\[
\mathrm{SE}=-\frac{1}{\log K}\sum_{k=1}^{K}q_k\log q_k ,
\]
which is high when the power is spread evenly over frequencies and low when it is concentrated at a few.

Linear unpredictability measures how poorly a linear model predicts the window. An autoregression of order $p$ is fitted with ridge regularization on the first $n_{\mathrm{tr}}=\lfloor 0.7n\rfloor$ values,
\[
(\hat{b},\hat{\mathbf{a}})=\operatorname*{arg\,min}_{b,\,\mathbf{a}}\sum_{t=p+1}^{n_{\mathrm{tr}}}\Bigl(x_t-b-\sum_{j=1}^{p}a_jx_{t-j}\Bigr)^2+\lambda\lVert\mathbf{a}\rVert^2 ,
\]
where the strength of the regularization is scaled to the fitted values,
\[
\lambda=\frac{0.1}{p}\sum_{j=1}^{p}\sum_{t=p+1}^{n_{\mathrm{tr}}}\bigl(x_{t-j}-\bar{x}_{(j)}\bigr)^2 ,
\]
with $\bar{x}_{(j)}$ the mean of $x_{t-j}$ over $t=p+1,\dots,n_{\mathrm{tr}}$. The model then predicts each remaining value from the observed values before it, $\hat{x}_t=\hat{b}+\sum_{j=1}^{p}\hat{a}_jx_{t-j}$ for $t>n_{\mathrm{tr}}$. Its mean-squared error over these values is
\[
\mathrm{MSE}_p=\frac{1}{n-n_{\mathrm{tr}}}\sum_{t>n_{\mathrm{tr}}}(x_t-\hat{x}_t)^2,
\]
which is in units of the window variance because the window is standardized. The order is chosen from $p\in\{8,16,32\}$ by this error, and the characteristic is
\[
\mathrm{LU}=\log\Bigl(1+\min_{p}\mathrm{MSE}_p\Bigr),
\]
which stays close to the MSE when it is small and compresses rare large values.

\paragraph{Level and distribution.}
The KPSS statistic~\citep{kwiatkowski1992kpss} measures how much the level of the window drifts. It comes from a test of whether the level of the window stays constant. It accumulates the deviations from the mean, $e_t=x_t-\bar{x}$, into partial sums $S_t=\sum_{s=1}^{t}e_s$, which wander far from zero when the level drifts. Their size is scaled by $\hat{\sigma}^2$, an estimate of the variance of the deviations that also accounts for their correlation up to lag $\ell$,
\[
\eta=\frac{1}{n^2\hat{\sigma}^2}\sum_{t=1}^{n}S_t^2,\qquad
\hat{\sigma}^2=\frac{1}{n}\sum_{t=1}^{n}e_t^2+\frac{2}{n}\sum_{j=1}^{\ell}\Bigl(1-\frac{j}{\ell+1}\Bigr)\sum_{t=j+1}^{n}e_te_{t-j}.
\]
The lag $\ell$ is chosen separately for each window by the automatic rule of \citet{hobijn2004kpss}, as implemented in statsmodels.

Excess kurtosis compares the fourth moment of the deviations with their squared second moment,
\[
g_2=\frac{n^{-1}\sum_{t=1}^{n}(x_t-\bar{x})^4}{\bigl(n^{-1}\sum_{t=1}^{n}(x_t-\bar{x})^2\bigr)^2}-3,\qquad
\kappa=\frac{n-1}{(n-2)(n-3)}\bigl((n+1)\,g_2+6\bigr).
\]
Subtracting 3 makes $g_2$ equal to 0 for a normal distribution, so positive values indicate heavier tails, and the second expression applies the usual small-sample bias correction.

\paragraph{Distribution comparison.}
The signal analysis uses complete 512-observation windows with stride 512 from the training set of each source dataset, called a source below. The eligible pools contain 11,947,447 manufacturing windows and 938,047 \pile{} windows. Sampling approximately 5\% without replacement within each source, with seed 42, rounding and a minimum of one window, yields 597,372 windows from 64 manufacturing sources and 46,902 windows from 103 \pile{} sources.

Let $N_s$ and $n_s$ be the eligible and sampled counts for source $s$, and let $I_{sj}$ contain its sampled windows with valid values $v_{si,j}$ for characteristic $j$. With $w_s=N_s/n_s$, the weighted empirical cumulative distribution function for sample $g\in\{\mathrm{M},\mathrm{P}\}$, manufacturing or general, is
\begin{equation}
  \widehat F_{g,j}(x)=
  \frac{\displaystyle\sum_{s\in g}\sum_{i\in I_{sj}}
     w_s\,\mathbb{I}[v_{si,j}\leq x]}
       {\displaystyle\sum_{s\in g}\sum_{i\in I_{sj}}w_s}.
  \label{eq:weighted-feature-cdf}
\end{equation}
For characteristic $j$, the between-sample W1 is the area between the two distribution functions \citep{vallender1974calculation},
\begin{equation}
  W_{1j}=\int_{-\infty}^{\infty}\bigl|\widehat F_{\mathrm{M},j}(x)-\widehat F_{\mathrm{P},j}(x)\bigr|\,dx,
  \label{eq:characteristic-w1}
\end{equation}
computed on the full valid support without binning or clipping. The weights preserve the contributions of eligible source windows rather than weighting all sources equally. Nonfinite values are excluded separately for each characteristic.

\paragraph{Sampling uncertainty.}
For $D_j(x)=\widehat F_{\mathrm{M},j}(x)-\widehat F_{\mathrm{P},j}(x)$, a rescaled survey bootstrap assesses window-sampling uncertainty within the fixed observed source frames \citep{rao1988resampling}. In each source with $1<n_s<N_s$, replicate $b$ draws $n_s-1$ times with replacement from the sampled windows. If window $i$ occurs $k_{si}^{(b)}$ times, its replicate weight is
\begin{equation}
  w_{si}^{(b)}=w_s\left\{1+\sqrt{1-\frac{n_s}{N_s}}
     \left[\frac{n_s k_{si}^{(b)}}{n_s-1}-1\right]\right\}.
  \label{eq:survey-bootstrap-weight}
\end{equation}
Census sources retain their weights, and noncensus sources with one sampled window are held fixed. Draws are shared across all ten characteristics, and valid-weight numerators and denominators are recomputed in each replicate.

Across 4,999 replicates with master seed 20261103, the 95th percentile of $\max_{j,x}|D_j^{(b)}(x)-D_j(x)|$, evaluated at all distinct observed thresholds after ties, is $q_{0.95}=0.0065282$. To account conservatively for the fixed noncensus singleton sources, let $U_g=\sum_{s\in g:\,n_s=1<N_s}(N_s-1)$ and let $\nu_{gj}$ be the observed valid window count. Here, $U_{\mathrm{P}}=190$ across 11 sources and $U_{\mathrm{M}}=37$ across 3 sources. The approximate 95\% simultaneous bands are
\begin{equation}
  D_j(x)\pm h_j,\qquad
  h_j=q_{0.95}+\frac{2U_{\mathrm{P}}}{\nu_{\mathrm{P}j}}
                 +\frac{2U_{\mathrm{M}}}{\nu_{\mathrm{M}j}},
  \label{eq:feature-band}
\end{equation}
intersected with $[-1,1]$. The correction affects the bands, not W1. For each of the ten characteristics, the band excludes zero at some thresholds.

\paragraph{Relative W1 magnitude.}
For each sample, 1,000 splits form two disjoint groups of 32 sources, retaining the window weights in \cref{eq:weighted-feature-cdf}. Let $R_{g,j,b}$ denote the resulting within-sample W1 for sample $g$, characteristic $j$ and split $b$. The relative-magnitude score $R_m$ of \cref{sec:signal-chars}, written $R_{m,j}$ for characteristic $j$, is the fraction of the 2,000 within-sample W1 values that do not exceed the between-sample W1, $W_{1j}$,
\begin{equation}
  R_{m,j}=\frac{1}{2{,}000}
       \sum_{g\in\{\mathrm{M},\mathrm{P}\}}\sum_{b=1}^{1{,}000}
       \mathbb{I}[R_{g,j,b}\leq W_{1j}].
  \label{eq:w1-reference-percentile}
\end{equation}
Each characteristic has its own reference of 2,000 within-sample W1 values, to which the two samples contribute equally. The score ranges from 0 to 1.

\subsection{Computation of the embedding score}
\label{app:embedding}

The embedding analysis uses the same window samples and weights as the signal analysis (\cref{app:distribution-comparison}): 46,902 general windows and 597,372 manufacturing windows, with weight $w_s=N_s/n_s$ for a sampled window of source $s$. Each window yields a vector of 1,024 dimensions by averaging the embeddings of its 64 patches in the final layer of the general backbone, and each vector is scaled to unit Euclidean norm. Neighbor distances are computed exactly over the full set $G$ of general windows, and a general window is excluded from its own neighbors. The 50 neighbors are counted without weights; the weights enter only when scores are converted to percentiles and summarized.

Let $s_i$ and $w_i$ be the score and weight of general window $i$. The weighted percentile of a score $s$ is
\begin{equation}
  P(s)=100\,
  \frac{\displaystyle\sum_{i\in G}w_i\left(\mathbb{I}[s_i<s]+\tfrac12\,\mathbb{I}[s_i=s]\right)}
       {\displaystyle\sum_{i\in G}w_i},
  \label{eq:embedding-percentile}
\end{equation}
which assigns tied scores the midpoint of their weighted percentile range. The same weights are used for the quantiles and proportions of the manufacturing windows and of each ISIC division.

For the left panel of \cref{fig:embedding}, 8,000 windows per sample are drawn without replacement, reduced to 50 dimensions with PCA and projected to two dimensions with t-SNE \citep{vandermaaten2008tsne}. The contours come from a weighted Gaussian kernel density estimate of the projected general windows, with levels at the weighted 10th and 50th percentiles of the density values at those windows. The projection and its contours are used only for display; the right panel uses the full-space scores of all sampled windows.

\subsection{Characteristics of the downstream datasets}
\label{app:downstream-chars}

\begin{figure}[p]
  \centering
  \includegraphics[width=\linewidth]{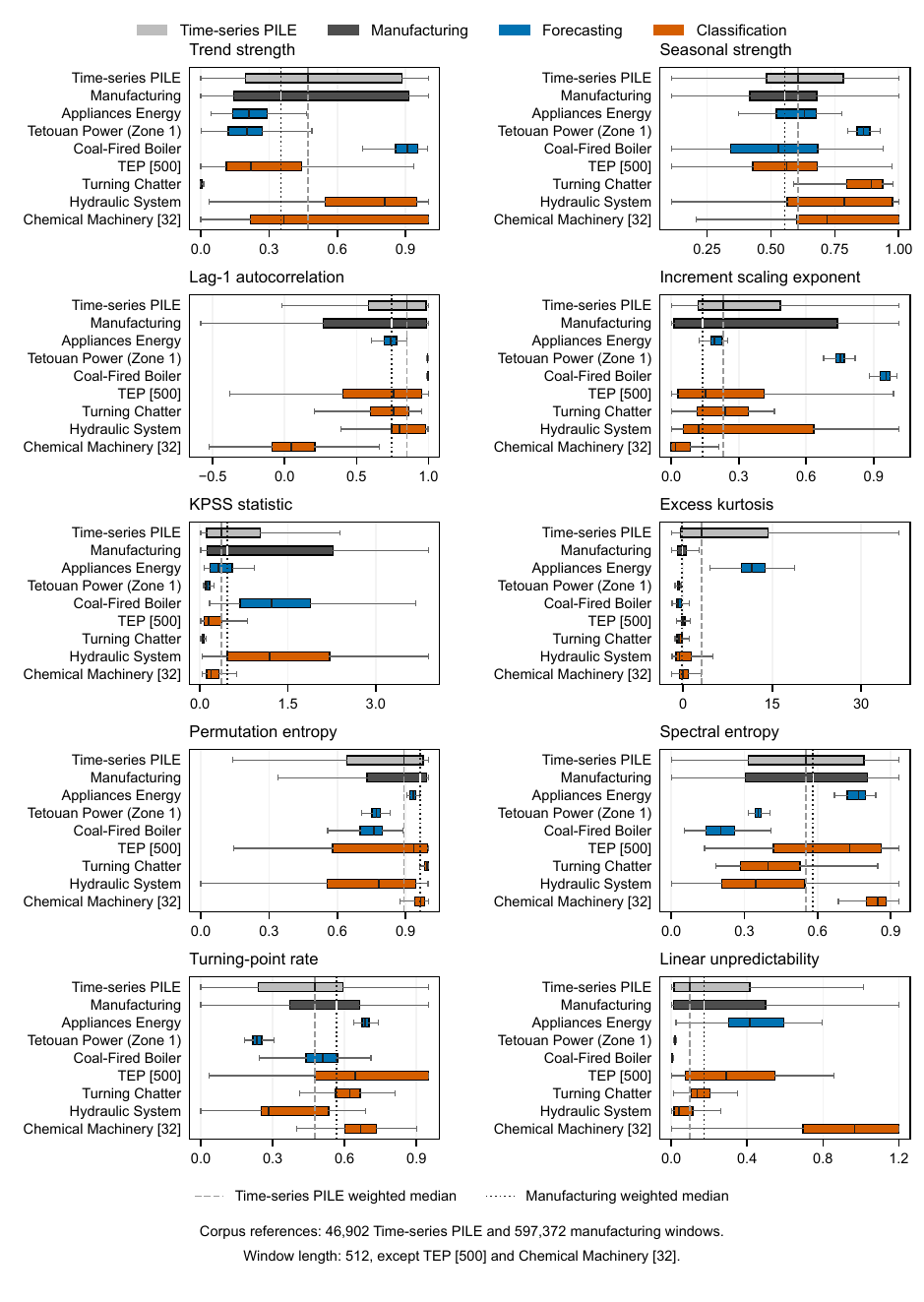}
  \caption{Signal characteristics of the seven downstream datasets alongside the general and manufacturing samples. Boxes show quartiles and medians, and whiskers extend to the most extreme values within 1.5 interquartile ranges. Before the boxes are computed, values are clipped to the weighted pooled 1st and 99th percentiles of each characteristic.}
  \label{fig:features}
\end{figure}

\Cref{fig:features} places the seven downstream datasets of the main evaluation against the general and manufacturing samples and the window weights of \cref{tab:w1-relative-size}, with nonfinite values excluded separately for each characteristic. The datasets are Appliances Energy, Tetouan Power (Zone~1), Coal-Fired Boiler, TEP, Turning Chatter, Hydraulic System and \chemtask{}; the confidential \sitetask{} data are not included. Windows have 512 observations, except for TEP (500) and \chemtask{} (32), and are not padded or concatenated across independent runs. Each characteristic is computed with the window's own length $n$; with 32 observations, only the autoregressive order 8 and the increment lags 2, 4, 8 and 16 are available. The shorter windows limit the comparability of these two datasets. Before the boxes are computed, values are clipped to the weighted 1st and 99th percentiles of each characteristic, pooled over the two samples and the seven datasets with unit weights for the downstream windows. The clipping changes 35 of the 90 boxes, including three upper quartiles and no median, and does not enter the comparison in \cref{tab:w1-relative-size}.

\datarevisionsfalse
\section{Linear-Probe Settings}
\label{app:hp}

\Cref{tab:hp} lists the training settings and the hyperparameter search space of the linear probes in \cref{sec:experiments}. The general backbone and \mfm{} use the same settings and search space in every task.

\begin{table}[htb]
  \centering
  \small
  \caption{Linear-probe settings and hyperparameter search space, shared by both backbones.}
  \label{tab:hp}
  \tablesetup
  \begin{tabular*}{\linewidth}{@{\extracolsep{\fill}} l l l @{}}
    \toprule
    \hd{Setting} & \hd{Forecasting} & \hd{Classification} \\
    \midrule
    \multicolumn{3}{@{}l}{\textit{Shared by both task types}} \\[3pt]
    Linear probe & \multicolumn{2}{l}{Linear layer with dropout 0.1 on frozen backbone embeddings} \\
    \cmidrule{1-3}
    Optimizer & \multicolumn{2}{l}{AdamW, weight decay 0.01, gradient-norm clipping at 0.5} \\
    \cmidrule{1-3}
    Learning-rate grid & \multicolumn{2}{l}{\{1e-5, 5e-5, 1e-4, 5e-4, 1e-3, 5e-3, 1e-2, 5e-2, 1e-1\}} \\
    \midrule
    \multicolumn{3}{@{}l}{\textit{Different between task types}} \\[3pt]
    Learning-rate schedule & One-cycle, peak at 30\% of steps & Constant \\
    \cmidrule{1-3}
    Epochs & 20 & 10 \\
    \cmidrule{1-3}
    Early-stopping patience & 3 & 3 \\
    \cmidrule{1-3}
    Batch-size grid & \{128, 256\} & \{64, 128\} \\
    \cmidrule{1-3}
    Validation metric & MSE (minimized) & Macro-F1 (maximized) \\
    \bottomrule
  \end{tabular*}
\end{table}

\end{document}